\documentclass[journal]{IEEEtran}
\usepackage{cite}
\usepackage{amsmath}
\usepackage{amssymb}
\usepackage{newtxtext,newtxmath}
\usepackage{graphicx}
\usepackage{booktabs}
\usepackage{tabularx}
\usepackage{array}
\usepackage{url}
\usepackage[hidelinks]{hyperref}
\usepackage{placeins}
\newcolumntype{L}{>{\raggedright\arraybackslash}X}
\newcolumntype{P}[1]{>{\raggedright\arraybackslash}p{#1}}
\newcommand{\mm}{\,mm}
\newcommand{\Normal}{\mathcal{N}}
\newcommand{\tr}{\operatorname{tr}}

\begin{document}

\title{Observability-Aware Surface-Driven Liver Navigation: Calibrated Per-Target Certificates and Sensing
Decisions}

\author{Bowen~Xiang and Haoran~Zhang
\thanks{This work has been submitted to the IEEE for possible publication. Copyright may be transferred without notice, after which this version may no longer be accessible.\protect\newline\hspace*{1em}This work was supported by Vanderbilt University's Innovation Catalyst Fund. (Corresponding author:
Bowen Xiang.)\protect\newline\hspace*{1em}B. Xiang and H. Zhang are with the Department of Biomedical Engineering, Vanderbilt University, Nashville,
TN 37235 USA, and also with Xiangshu MedTech, Hangzhou, Zhejiang, China (e-mail: bowen.xiang@vanderbilt.edu).}}

\markboth{}{Xiang and Zhang: Observability-Aware Surface-Driven Liver
Navigation}

\maketitle

\begin{abstract}
\textit{Objective:} Surface-driven liver navigation estimates where hidden targets moved but not, per target,
whether the estimate can be trusted, whether more surface data could help, or what to measure instead. We answer these three questions with measured error rates. \textit{Methods:} Nested Gaussian conditioning
of a finite-element registration posterior splits each target's uncertainty into an access floor, a model-error
floor, a sensor-limited and an acquisition-limited part, each mapped to an action: escalate to a subsurface
modality, improve the model, improve sensing, or acquire more views. The probability that the error is within a
tolerance certifies the target, and an identifiability rule states which error terms surface data can calibrate.
Certificates and calls were tested on real phantom deformation from two sources, an independent nonlinear
simulator and one porcine liver in vivo, with pre-registered criteria. \textit{Results:} On an independent
laboratory's phantoms (pre-registered; simulated surface crops), 95\% coverage was 0.954, and 1.3\% of targets
certified at 5\mm\ exceeded 5\mm, against 7.3\% of all targets. Small anterior views broke the certificates through
rigid-pose ambiguity; larger views restored them. In simulation, calls made before
incision held and goal-oriented views beat strain-energy guidance. In vivo, the pre-registered test failed.
\textit{Conclusion:} Per-target certificates can be calibrated and turned into sensing decisions, but only with
interior error calibrated on comparable tissue and a view that fixes the rigid pose. \textit{Significance:} The
method gives surface-driven navigation a per-target test of whether surface data suffice and of what to measure
next, such as intraoperative ultrasound.
\end{abstract}


\section{Introduction}
\label{sec:intro}

\begin{figure*}[!p]
\centering
\includegraphics[width=\textwidth]{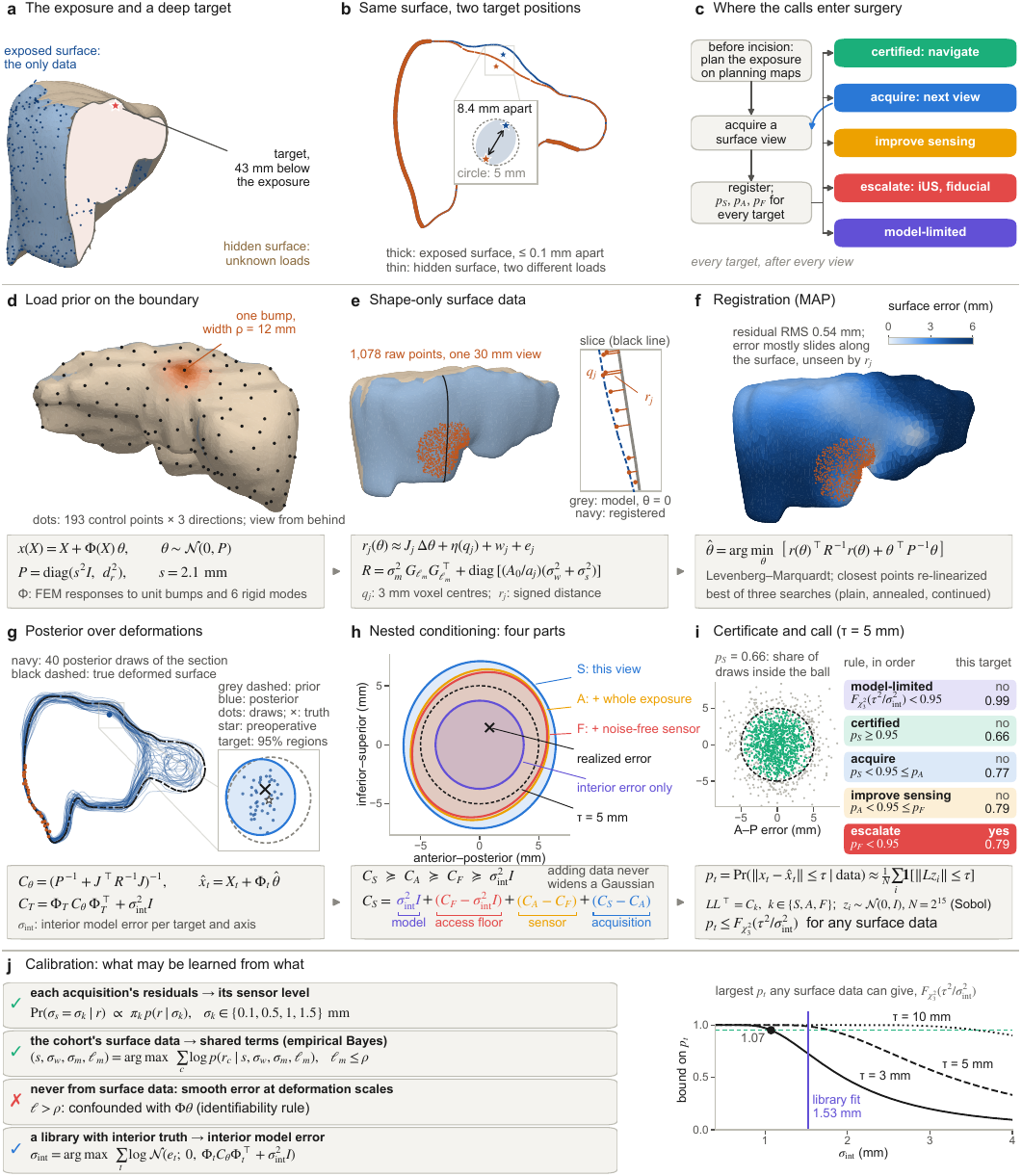}
\caption{The problem, the method and its use on one in-silico liver and target (simulation only; primary model).
Panels d--j show each step's output with its equation. (a) A surface sensor sees only
the exposed anterior surface (blue); the target (star) lies 43\mm\ beneath it. (b) Access floor: two deformations
admitted after noise-free acquisition of the whole exposure ($\pm2$ SD along the target's least-determined
direction) differ by at most 0.1\mm\ on the exposed surface (thick lines) but place the target 8.4\mm\ apart. (c)
Where the calls enter surgery (iUS: intraoperative ultrasound). (d) Load prior: bumps at 193 boundary control
points, plus six rigid modes. (e) One 30\mm\ view of simulated sensor data (0.5\mm\ noise) on the independent
simulator's deformation. (f) Registered surface coloured by surface-point error. (g) Forty posterior draws on the
target's section; inset: its 95\% regions. (h) The target's 95\% regions under $C_S$, $C_A$, $C_F$ and
the interior error alone; their differences are the parts of (\ref{eq:decomp}), with the floor split in two. (i) $p_S$ as the share of $2^{15}$ quasi-Monte Carlo draws within $\tau$ (subset shown), and the
rule of Section~\ref{sec:decomp} with this target's values: under the model, the access floor keeps $p_F$ below
0.95, so the call is escalate. (j) Calibration protocol (here $\sigma_m$ came from interior truth) and the bound (\ref{eq:bound}): above $\sigma_{\mathrm{int}}=1.07$\mm\ no surface data
can certify 3\mm.}
\label{fig:concept}
\end{figure*}

\IEEEPARstart{S}{oft-tissue} navigation systems that register preoperative images to the operating field through
the organ surface (stylus swabs, laser range scans, depth cameras) all make the same unstated bet: that the visible
surface determines where the hidden targets went. The bet does not always pay. In the Image-to-Physical Liver
Registration Sparse Data Challenge, target errors were only weakly correlated across methods
\cite{heiselman2024challenge}; fitting an elastic model to a partial surface does not guarantee a correct volume
displacement \cite{mestdagh2024organ}; learned volume-to-surface methods acknowledge ambiguous cases without
quantifying them \cite{pfeiffer2020v2s,liu2026pivots}; and even the rigid alignment of a partial surface to a
complete one is ambiguous \cite{yang2025p2p}. Generic registration uncertainty is only weakly to moderately
associated with actual error \cite{luo2019monotonic,luo2019applicability}, so it is not by itself a safety signal.
A display that shows a hidden tumour a few millimetres from where it is invites the very errors navigation is meant
to prevent, and it does not tell the surgeon which targets to check with intraoperative ultrasound. Biomechanical
registration methods reconstruct the unknown boundary conditions from sparse surface data, for example by fitting
support conditions \cite{rucker2014mechanics}, by linearized iterative boundary reconstruction
\cite{heiselman2020libr}, regularized Kelvinlets \cite{ringel2023kelvinlet}, optimal control of surface forces
\cite{mestdagh2024organ} or atlases of precomputed deformations \cite{dumpuri2007atlas}; co-rotational finite
elements handle large deformation \cite{peterlik2018fast}, and ligament boundary conditions can be estimated with a
reduced-order Kalman filter \cite{nikolaev2020boundary}. Most return point estimates, and any of them could in
principle supply the linearization point used below.

The closest prior work predicts registration error from the layout of the data. Strain energy decay (SED)
estimates the target error that elastic registration leaves from the dispersion of strain energy away from data
constraints \cite{heiselman2021sed} and flags vulnerable regions \cite{heiselman2022spie}. It does not separate
error that more surface data could remove from error that it cannot, it carries no load prior or sensor model, and
it is not tied to a decision with a measured error rate. Bayesian registration can report uncertainty
\cite{simpson2012probabilistic,risholm2013bayesian,lefolgoc2017quantifying,dalca2019unsupervised}, conditioning a
shape or Gaussian process model on partial observations yields a posterior over the rest of the shape
\cite{albrecht2013posterior,luthi2018gpmm}, and goal-oriented optimal experimental design (GOODE) places sensors to
reduce uncertainty in a prediction \cite{attia2018goode,wu2021goal,neuberger2024goal}; likelihood-informed subspaces
split parameter directions into data-dominated and prior-dominated ones \cite{cui2014lis}, and viewpoint selection
has been studied for rigid laparoscopic registration \cite{robu2017viewpoint}. Surrogate-driven respiratory motion
models pose a similar surface-to-interior question outside surgery \cite{mcclelland2013review}. None of these
restricts the data to an accessible surface, certifies insufficiency, or calibrates the result against interior
truth. Resampling
the data \cite{kybic2010bootstrap} misses the error in directions the data do not inform, and conformal prediction
\cite{angelopoulos2023conformal} needs labelled errors from cases exchangeable with the new one.

For each hidden target the surgeon faces three questions (Fig.~\ref{fig:concept}a--c). Can its estimated position be
trusted to a tolerance $\tau$? If not, is surface sensing fundamentally insufficient through this exposure, or has
the surface not yet been acquired, or sensed, well enough? And what should be measured next: another view, a better
sensor, or a subsurface measurement? We answer all three with one quantity. Under a linear-Gaussian model the target
covariance splits, by conditioning on nested data sets, into a part that further views through the exposure can
remove, a part that a better sensor removes, and floors that no surface data through this exposure remove. This is standard Gaussian
conditioning, not a new theorem; the contribution is the computable surgical formulation, its calibration and the
measured performance of the decisions built on it. The answers hold under a stated biomechanical prior, load model
and sensor model, around the registration solution that the rigid alignment selects. The contributions are:
\begin{enumerate}
\item A computable per-target split of uncertainty into an access floor, a model-error floor, a sensor-limited and
  an acquisition-limited part, with a decision rule that maps each target to one action, and planning maps
  computed before incision.
\item An identifiability rule for calibration from surface data, and calibrated per-target certificates on real
  phantom deformation: post hoc on the benchmark that shaped the model and pre-registered on an independent
  laboratory's phantoms, compared with risk scores and conformal certificates.
\item Tests of four of the five calls against the actions they recommend, and of the method's limits: rigid-pose
  ambiguity in small views, and a pre-registered in vivo test that failed.
\end{enumerate}
Each confirmatory analysis was fixed in a time-stamped plan before its outcome was computed (Supplementary Section
S16 lists what was known when each plan was fixed). Post hoc analyses
are labelled post hoc, failed pre-registered criteria are reported as failures, and simulation results are labelled
simulation only.

\section{Methods}
\label{sec:method}

\subsection{Model}
\label{sec:model}
Each procedure is specified by the preoperative organ mesh with its targets, an access model (the accessible part
$\mathcal{A}$ of the boundary and the candidate acquisitions), a load prior and a sensor model. A quadratic
tetrahedral finite element mesh ($\nu=0.45$) carries a load basis: Gaussian displacement bumps of width
$\rho=12$\mm\ at control points 15\mm\ apart on a support region of the boundary, plus six rigid modes. With
prescribed displacements as the only load, the coefficients $\theta$ are in millimetres and Young's modulus drops
out. The displacement at a point $X$ is $u(X)=\Phi(X)\theta$, with prior $\theta\sim\Normal(0,P)$,
$P=\operatorname{diag}(s^2 I,\,d_r^2)$.

Sensors are shape-only. Raw points are averaged in 3\mm\ voxels, and each voxel centre $q_j$ contributes its
signed distance to the deformed surface, re-linearized at the closest point at every iterate:
\begin{equation}
r_j(\theta) \approx J_j\,\Delta\theta + \eta(q_j) + w_j + e_j .
\label{eq:obs}
\end{equation}
Here $\eta$ is a smooth discrepancy field (amplitude $\sigma_m$, correlation length $\ell_m$), $w_j$ a rough model
error ($\sigma_w$) and $e_j$ sensor noise ($\sigma_s$ per raw point). Both white terms are defined per unit area, so
the information of densely sampled surface converges to an integral and the floor does not depend on how finely
the surface is sampled (Supplementary Section S2). The maximum a posteriori estimate is found by
Levenberg--Marquardt from three searches (plain, noise annealing, prior continuation), keeping the lowest
objective. At the converged linearization, $C_\theta=(P^{-1}+J^\top R^{-1}J)^{-1}$ and
\begin{equation}
C_T \;=\; \Phi_T\, C_\theta\, \Phi_T^\top \;+\; \sigma_{\mathrm{int}}^2 I ,
\label{eq:target-cov}
\end{equation}
where $\Phi_T$ stacks the rows of $\Phi$ at the targets and $\sigma_{\mathrm{int}}^2 I$ is interior model error
per target and axis, which surface data are taken not to reduce. An uncertain sensor level is given a discrete
prior over profiles, which makes the target predictive a Gaussian mixture. Fig.~\ref{fig:concept}d--g shows each step on one target.

\subsection{Decomposition and Decision Rule}
\label{sec:decomp}
Let $S$ be the data acquired so far and $A$ a virtual acquisition of the whole access region. Three target
covariances follow from (\ref{eq:target-cov}): $C_S$ (current data), $C_A$ (current data plus the whole access
region at the current sensor level) and $C_F$ (the same with the sensor noise set to zero). Then, exactly,
\begin{equation}
C_S \;=\; \underbrace{C_F}_{\text{floors}} +
\underbrace{(C_A - C_F)}_{\text{sensor}} +
\underbrace{(C_S - C_A)}_{\text{acquisition}} ,
\label{eq:decomp}
\end{equation}
and each bracket is positive semidefinite, because adding data or removing noise never increases a Gaussian
posterior covariance (Fig.~\ref{fig:concept}h). The floor splits further into the access floor $C_F-\sigma_{\mathrm{int}}^2 I$ and the
model-error floor $\sigma_{\mathrm{int}}^2 I$; Fig.~\ref{fig:concept}b shows an access floor. Each part maps to one action: the access floor to escalation (a
subsurface modality or another exposure), the model-error floor to a better biomechanical model, the sensor-limited
part to better sensing and the acquisition-limited part, which acquiring the whole exposure would remove, to further
views. $C_A$ and $C_F$ depend only on geometry,
access, prior and sensor, so they can be computed before incision.

For a target $t$ and tolerance $\tau$,
\begin{equation}
p_t \;=\; \Pr\bigl(\lVert x_t-\hat x_t\rVert\le\tau \,\big|\, \text{data}\bigr)
\label{eq:pt}
\end{equation}
is evaluated under $C_S$, $C_A$ and $C_F$ (quasi-Monte Carlo with $2^{15}$ Sobol points), giving $p_S$, $p_A$ and
$p_F$. With $\alpha=0.05$ the calls are checked in order (Fig.~\ref{fig:concept}i): \emph{model-limited} if
$F_{\chi^2_3}(\tau^2/\sigma_{\mathrm{int}}^2)<1-\alpha$; otherwise \emph{certified} if $p_S\ge1-\alpha$;
\emph{acquire} if $p_S<1-\alpha\le p_A$; \emph{improve sensing} if $p_A<1-\alpha\le p_F$; and \emph{escalate} if
$p_F<1-\alpha$. Escalation states that the surface through this exposure cannot certify $\tau$ under the model,
not that the error will exceed $\tau$. The model-limited branch was added after the pre-registered analyses, which
reported its targets as escalate. The tolerances $\tau\in\{3,5,10\}$\mm\ and $\alpha$ were fixed before the first
experiment. Under a correct model the posterior variance is the Bayes risk; it is not a bound on any single
case, which is why calibration on targets the model never saw is the evidence that matters. Because
$C_F\succeq\sigma_{\mathrm{int}}^2 I$ and adding an independent centred Gaussian cannot increase the probability of
a centred ball (Anderson's inequality),
\begin{equation}
p_t \;\le\; F_{\chi^2_3}\!\left(\tau^2/\sigma_{\mathrm{int}}^2\right)
\quad\text{for every surface data set},
\label{eq:bound}
\end{equation}
so a target can be certified at $\tau=3$\mm\ from surface data only if $\sigma_{\mathrm{int}}\le1.07$\mm\ per axis.

\subsection{Identifiability Rule and Calibration}
\label{sec:identifiability}
The hyperparameters are $s$, $\sigma_s$ (per acquisition), $\sigma_w$, $\sigma_m$, $\ell_m$ and
$\sigma_{\mathrm{int}}$. Separating model inadequacy from observation error is the Kennedy--O'Hagan problem
\cite{kennedy2001calibration}: without realistic prior information, discrepancy and physical parameters are
confounded and calibration is biased and overconfident \cite{brynjarsdottir2014learning}. Fitting all of them by
empirical Bayes (EB) on surface data fails in exactly this way, invisibly to the posterior
(Section~\ref{sec:res-ident}). The rule we derive (Fig.~\ref{fig:concept}j) is: 1) per-acquisition sensor levels are identifiable
from surface data, and each is inferred from its own residuals under a discrete mixture prior (0.1, 0.5, 1 and
1.5\mm) whose weights are fitted by EB; 2) long-range error terms are confounded with deformation, so the shared
discrepancy is restricted to $\ell_m\le\rho$, acquisition-specific smooth errors are excluded, and $s$, $\sigma_w$,
$\sigma_m$ and $\ell_m$ are fitted by EB on the cohort's surface data ($\sigma_m$ on interior truth where small views
cannot fix it); 3) interior model error is not identifiable from surface data, so $\sigma_{\mathrm{int}}$ is fitted
on a calibration library with interior ground truth and carried over unchanged.

\subsection{Acting on the Calls}
\label{sec:acting}
Fig.~\ref{fig:concept}c shows where the calls enter surgery. Before incision, the model is linearized at $\theta=0$, and $C_A$ and $C_F$ at every interior vertex give planning
maps (surface suffices, improve sensing, escalate). During surgery, a candidate view's predicted gain is exact under
the linearized model; the goal policy picks the view with the largest drop in $\tr(C_T)$ over the targets at stake
(A-optimal GOODE \cite{attia2018goode}), against maximum new coverage, surface uncertainty sampling, SED guidance,
D-optimal design and random choice, and acquisition stops either when predicted gains run out or when the targets
are certified. For escalation, a subsurface landmark localized with noise $s_{\mathrm{loc}}$ (tracked ultrasound or
a fiducial) is one more linear observation of $\theta$, and conditioning gives exact updates; the goal placement
certifies the most targets. A spatially correlated interior error (Mat\'ern 3/2 or squared-exponential kernel,
fitted on interior truth) leaves every single-target certificate unchanged but lets a nearby landmark inform a
target's own model error (Supplementary Section S12). SED enters through its prospective metric $S_p$
\cite{heiselman2021sed}, by its ranking only.

\subsection{Data}
\label{sec:exp-data}
\emph{Sparse Data Challenge} (real deformation, phantom) \cite{heiselman2024challenge}: 159 bead targets and 112
sparse surface datasets in four deformation states (coverage 20 to 44\%; simulated noise on 84 datasets);
non-rigid target motion averaged 2.9 to 4.8\mm\ by state (maximum 15.5\mm).
\emph{P2P in vitro} (real deformation, independent laboratory) \cite{yang2024boundary,yang2025p2p}: two gelatin
phantoms with 53 and 176 markers (173 segmented in one state), each deformed twice by wedges under the posterior side and imaged by CT;
observations are 200 simulated partial crops of each deformed CT surface (visibility 0.20 to 1.00), 120 for
surface calibration and 680 for testing (77,350 target-cases; a target-case is one target in one dataset, crop or
case). \emph{P2P in silico} (independent neo-Hookean simulator; simulation only) \cite{pfeiffer2020v2s,yang2025p2p}:
21 anatomies, 5 for a calibration library and 16 for testing (148 cases, 30 targets each in three depth bands);
open (anterior) and laparoscopic access; 30\mm\ candidate views with 0.5\mm\ sensor noise. The library gave
$s=2.06$\mm, $\sigma_m=0.4$\mm\ and $\sigma_{\mathrm{int}}=1.53$\mm. \emph{DePoLL} (in vivo, one animal)
\cite{modrzejewski2019depoll}: one porcine liver in 13 intraoperative states, 45 metal balls as targets and 15
surface clips, with a stereo-laparoscope surface reconstruction covering 1.4 to 8.1\% of the liver; non-rigid ball
motion averaged 18.6\mm, about five times that of the challenge phantoms. All data are public; the DePoLL animal data were
acquired by their providers \cite{modrzejewski2019depoll}, and no new human or animal experiments were performed
for this study.

\subsection{Evaluation Design and Statistics}
\label{sec:exp-list}
Supplementary Section S1 lists every experiment (Table S1) with its protocol, primary criteria, status and go/no-go
decision, and Section S16 every deviation; each result below carries its status. Certificates are judged against
realized target error by the coverage of the 95\% region, the false-certified rate (share of certified
target-cases whose error exceeds $\tau$) read against the base rate (share of all target-cases above $\tau$), the
certified share, and the area under the receiver operating characteristic curve (AUC) of $1-p_t$ for error above
$\tau$ against that of SED's $S_p$. The recurring pass criteria were coverage in $[0.90,0.98]$, a false-certified
rate of at most 0.07 and an AUC at least SED's. On the challenge, models v2 (pre-registered) and v4 (post hoc,
revised under the identifiability rule after v2 failed) were evaluated leave one state out, every parameter fitted
on the other three states. On P2P, protocol P refits the surface-identifiable parameters on the 120 calibration
crops from surface data alone and carries $\sigma_{\mathrm{int}}=1.128$\mm\ (the challenge folds' mean) over;
calibration and test crops are different crops of the same four deformed surfaces, so a post hoc variant fits on the
other phantom only. In vivo, these parameters were fitted on all 13 surfaces from surface data alone, and
$\sigma_{\mathrm{int}}$ leave one state out on ball errors. The certificate uses interior ground truth only through terms fitted on a calibration
library ($\sigma_{\mathrm{int}}$; in simulation also $\sigma_m$ and the choice of load support), never on the
evaluation cases. Three baselines were added post hoc: simple risk scores ($S_p$, distance to the nearest data
point, depth) handed the certificate's certified share; the same scores calibrated by isotonic regression on
interior truth; and split-conformal certificates calibrated on labelled errors of other phantoms, states or library
cases. Resampling is by independent unit, never by target: a two-level cluster bootstrap over deformation states
and datasets or crops, over anatomies in simulation, and over the 13 states in vivo, with 2000 resamples. Intervals
are 95\% percentile intervals; a paired difference whose interval excludes 0 is significant in a two-sided
bootstrap test at $P<0.05$. With four deformation states from two phantoms, the P2P intervals are coarse.

\section{Results}
\label{sec:results}

\subsection{Can a Target's Estimated Position Be Trusted?}
\label{sec:res-q1}

\subsubsection{Calibration needs an identifiability rule}
\label{sec:res-ident}
The pre-registered challenge model (v2) failed: coverage of the 95\% region was 0.80, and the false-certified rates
were 0.79 and 0.28 at 3 and 5\mm\ (Table~\ref{tab:calibration}). Its diagnosis (post hoc; Fig.~S1) produced the
identifiability rule. One sensor level shared across acquisitions fitted neither the noise-free nor the noisy
datasets, and the misfit moved into the smooth discrepancy. A revision giving every acquisition its own smooth error
ran away under EB: on the first fold the 21 noisy datasets of the held-out state had a mean target error of 21.7\mm,
against 3.7\mm\ for rigid ICP, with 95\% coverage of 0.47. A twin-basin test explains this without targets: started
from its noise-free twin's solution, each noisy acquisition moved to a distorted solution, and the evidence preferred
the distorted ones by 1.1 to 40.3 nats. Within one acquisition, an error field correlated over deformation-like
scales is confounded with the deformation, so EB rewards the confound.

\subsubsection{Certificates on real deformation}
\label{sec:res-calibration}
\begin{figure*}[!t]
\centering
\includegraphics[width=\textwidth]{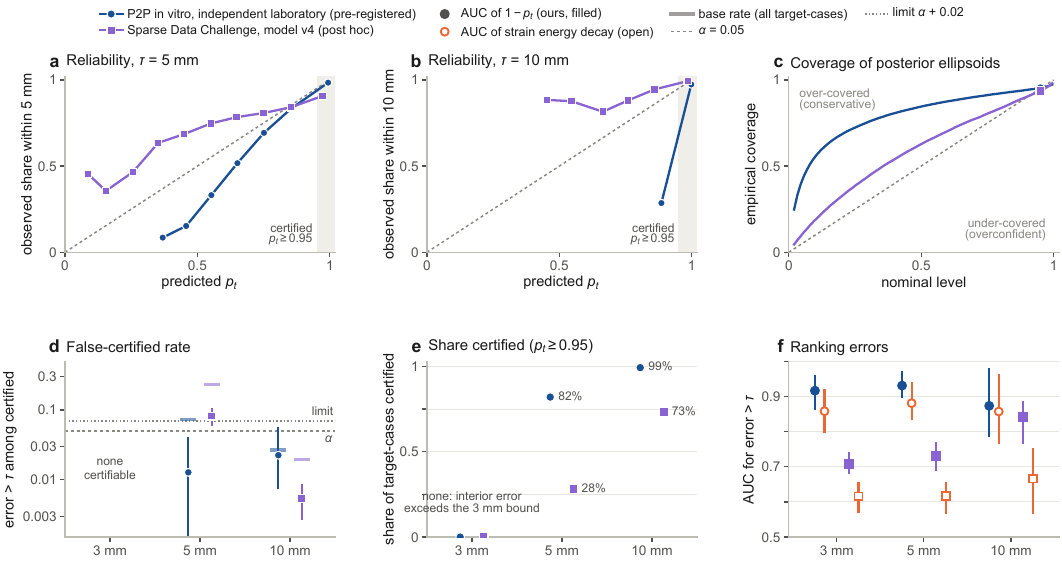}
\caption{Calibration on real deformation of liver phantoms. Navy circles: P2P in vitro, independent laboratory,
protocol P (pre-registered; 680 test crops; simulated crops of real deformed CT surfaces). Violet squares: Sparse
Data Challenge, model v4 (post hoc; 112 datasets). (a, b) Reliability of $p_t$ at 5 and 10\mm; shaded: certified
region $p_t\ge0.95$. (c) Coverage of the posterior ellipsoid at each nominal level. (d) False-certified rate (log
scale) with 95\% cluster-bootstrap intervals; bars: base rate; dashed: $\alpha$; dotted: the limit $\alpha+0.02$.
(e) Share certified. (f) AUC for error above $\tau$: $1-p_t$ (filled) against SED's $S_p$ (open). At 3\mm\ no
target-case is certifiable, as (\ref{eq:bound}) implies.}
\label{fig:calibration}
\end{figure*}

Under model v4 (post hoc; every v4 choice was made after seeing the 112 datasets), challenge coverage was 0.937
(0.918 to 0.954) and the false-certified rate was 0.005 at 10\mm\ with 73\% certified, but 0.082 (0.059 to 0.108)
at 5\mm\ with 28\% certified, narrowly above the 0.07 limit (Table~\ref{tab:calibration}, Fig.~\ref{fig:calibration}).
$1-p_t$ ranked errors better than SED (AUC 0.73 against 0.62; difference 0.11, 0.07 to 0.15). Nothing was
certifiable at 3\mm, because the fitted $\sigma_{\mathrm{int}}$ (1.09 to 1.16\mm) exceeds the 1.07\mm\ bound
(\ref{eq:bound}). Mean target error was 3.74\mm\ against 5.53\mm\ for rigid ICP; the two best challenge entries,
blinded to the targets, reached 3.08 and 3.31\mm\ \cite{heiselman2024challenge}. The point estimate is competitive
but not the most accurate; the contribution is the calibrated uncertainty around it. Fig.~S2 shows the per-target
calls on individual cases from both phantom sources, including a wrong-basin failure.

On the independent laboratory's phantoms (pre-registered), model v4 and its calibration rule were applied
unchanged: the surface-identifiable parameters were refitted on the 120 calibration crops from surface data alone,
and $\sigma_{\mathrm{int}}$ was carried over. Every evaluable criterion passed on its point estimate: coverage 0.954
(0.862 to 0.984); false-certified rate 0.013 (0.002 to 0.041) at 5\mm\ with 82\% certified, and 0.022 (0.007 to
0.056) at 10\mm\ with 99\% certified; AUC 0.931 against 0.881 for SED (difference 0.050, 0.030 to 0.065). Mean error
was 1.95\mm, against 3.20\mm\ for the rigid initial alignment. Freezing every challenge value (protocol F) was safe
but conservative (coverage 0.982). The result was weaker in three ways: in 4 of 680 crops the crop-only rigid
alignment fell into a wrong basin and every target was certified at 10\mm; the most deformed state covered only
0.810; and below the certification threshold $p_t$ was overconfident, with errors heavier-tailed than Gaussian (post
hoc; Supplementary Section S6). With the surface-identifiable parameters fitted on the other phantom only (post hoc,
specified before computation), the result stayed within the limits fixed in the plan but was less well calibrated:
coverage 0.928 (0.823 to 0.966) and false-certified rate 0.036 (0.013 to 0.075) at 5\mm\ with 80\% certified. Paired
with protocol P, coverage fell by 0.025 (0.013 to 0.040) and the false-certified rate rose by 0.024 (0.011 to 0.037);
a prior scale fitted on the more deformed phantom was not conservative on the other (Supplementary Section S15).

\begin{table}[!t]
\caption{Certificates on Real Deformation of Liver Phantoms}
\label{tab:calibration}
\centering
\scriptsize\setlength{\tabcolsep}{3pt}\begin{tabular}{@{}P{2.0cm}lll@{}}
\toprule
Evaluation, status & 95\% coverage & FC 5\mm & FC 10\mm \\
\midrule
Challenge v2, pre-reg. & 0.80 (0.77--0.84) & 0.28 (27\%) & 0.017 (69\%) \\
Challenge v4, post hoc & 0.937 (0.918--0.954) & 0.082 (28\%) & 0.005 (73\%) \\
P2P P, pre-reg. & 0.954 (0.862--0.984) & 0.013 (82\%) & 0.022 (99\%) \\
P2P F, pre-reg. (secondary) & 0.982 (0.940--0.998) & 0.007 (71\%) & 0.006 (86\%) \\
P2P other phantom, post hoc & 0.928 (0.823--0.966) & 0.036 (80\%) & 0.021 (96\%) \\
\bottomrule
\end{tabular}\\[2pt]
\parbox{\columnwidth}{\footnotesize FC: false-certified rate, with the share certified in parentheses. P, F: P2P
protocols P (surface parameters refitted on the cohort) and F (all challenge values frozen). 95\% two-level
cluster-bootstrap intervals. P2P observations are simulated crops of real deformed CT surfaces. At 3\mm\ nothing
was certified except under v2 (FC 0.79, 1.8\% certified).}
\end{table}

\subsubsection{Against risk scores and conformal certificates}
\label{sec:res-baselines}
A false-certified rate means little without the base rate, since certifying every target meets the 7\% limit
whenever fewer than 7\% exceed $\tau$ (Table~\ref{tab:baselines}; post hoc). At 5\mm\ the certificates'
false-certified rate was between a sixth and a half of the base rate in all five evaluations, and below that of
every simple risk score handed the same certified share, with every interval of the difference above 0. Calibrated
on interior truth and left to set their own threshold, the scores certified almost nothing on the challenge (0.1 to
0.5\%, calibrated on its other states) and on P2P when calibrated on the challenge (1.3 to 2.3\%); calibrated on the
other P2P states they certified 74\% against the model's 82\%. Under open access in simulation, however, depth calibrated on the same
simulator certified more than the model (80\% against 64\%) at a higher but valid false-certified rate, so the
prediction that the model would certify more than every calibrated score failed there. Split-conformal certificates
behaved as their assumption predicts. With labels from the same simulator they were valid and certified more than the model (77\% against 64\%,
at 2.0\% against 1.2\% false). With labels from the other phantom they certified 21\% with 5.9\% false, against the
model's 82\% with 1.3\% (difference in false-certified rate $-4.6$ points, $-6.1$ to $-1.4$), or 80\% with 3.6\%
with its surface terms also fitted on the other phantom. On phantom A the two were alike (90\% with 5.9\% false,
against 83\% with 3.5\%); on phantom B it certified nothing, because the heavy-tailed errors of phantom A's most
deformed state set its threshold above every probability there. Labelled errors improve a threshold when the labelled cases
resemble the new ones; across phantoms, the certificate, whose interior error came from a separate library, was the
more robust.

\begin{table*}[!t]
\caption{Certificates Against Risk Scores and Conformal Certificates at 5\,mm (Post Hoc)}
\label{tab:baselines}
\centering
\footnotesize\setlength{\tabcolsep}{4pt}\begin{tabularx}{\textwidth}{@{}P{3.7cm}lllLL@{}}
\toprule
Evaluation & Base rate & Ours & Same share (FC) & Calibrated score & Conformal C2 \\
\midrule
Challenge v4, Real & 0.232 & 28\% / 0.082 & 0.157 $S_p$; 0.155 distance & 0.5\% / 0.155 (distance; other states) & 23\% / 0.074 (other states) \\
P2P protocol P, Real & 0.073 & 82\% / 0.013 & 0.020 $S_p$; 0.019 distance & 2.3\% / 0.050 ($S_p$; challenge)\newline 74\% / 0.015 ($S_p$; other P2P states) & 21\% / 0.059 (other phantom)\newline 78\% / 0.015 (other states) \\
E3 goal, view 6, Sim & 0.053 & 48\% / 0.025 & 0.041 depth & --- & --- \\
E7-V open, planning, Sim & 0.042 & 64\% / 0.012 & 0.025 depth; 0.026 distance & 80\% / 0.032 (depth; library) & 77\% / 0.020 (library) \\
E7-V laparoscopic, planning, Sim & 0.074 & 40\% / 0.020 & 0.031 depth; 0.036 distance & 29\% / 0.024 (depth; library) & --- \\
\bottomrule
\end{tabularx}\\[2pt]
\parbox{\textwidth}{\footnotesize Cells: certified share / false-certified rate (FC); base rate: share of all
target-cases above 5\mm. Same share: a simple risk score certifying the model's share, lowest score first (every 95\%
interval of its FC minus ours lies above 0). Calibrated score: isotonic calibration on interior truth, certifying at
its own 0.95 threshold. Conformal C2: the model's threshold replaced by the conformal 95\% quantile of the
probability-integral transform of labelled errors. Parentheses: source of the labels. E3, E7-V: experiments of
Table S1. Real: phantom deformation; Sim: simulation only; ---: not evaluated.}
\end{table*}

\subsubsection{Through a clinical exposure}
\label{sec:res-exposure}
\begin{figure*}[!t]
\centering
\includegraphics[width=\textwidth]{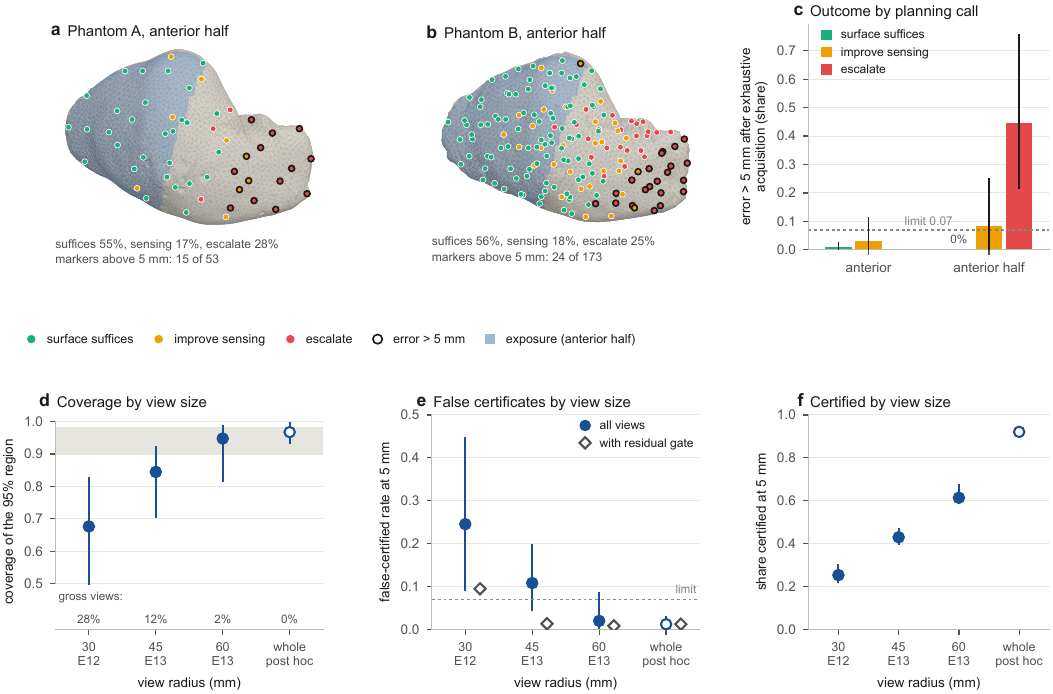}
\caption{Real phantom deformation seen through an anterior exposure (pre-registered; P2P in vitro, model frozen at
protocol P; observations simulated from the deformed CT surface with 0.5\mm\ noise). (a, b) Planning calls at 5\mm\
before any data for the anterior-half exposure of phantom A (state 2) and phantom B (state 4); black outline:
realized error above 5\mm\ after exhaustive acquisition. (c) Share above 5\mm\ after exhaustive acquisition by
planning call. (d--f) Certificates from partial views by view radius, 30\mm\ (failed), 45 and 60\mm\ (passed at
60\mm) and the whole anterior surface (post hoc): (d) coverage of the 95\% region with the share of gross views; (e)
false-certified rate at 5\mm, over all views and with the residual gate; (f) share certified. 95\% two-level
cluster-bootstrap intervals.}
\label{fig:exposure}
\end{figure*}

The released P2P crops include the loaded posterior side and carry no sensor noise. Re-observed as a clinical
anterior exposure would see them (pre-registered), the certificates from 30\mm-radius partial views failed
(Fig.~\ref{fig:exposure}d--f): coverage was 0.677 (0.50 to 0.83), and 24.5\% of the 25.3\% certified target-cases
exceeded 5\mm\ (9 to 45\%), although $1-p_t$ still ranked errors better than SED (AUC 0.734 against 0.685). In 28 of
the 100 views the mean error exceeded 10\mm, and in 25 of these the rigid pose from the view alone was already that
far off (post hoc): a small patch of a smooth anterior surface does not fix the pose, and the posterior around the
chosen basin cannot see the others. On the other 72 views coverage was 0.923 and the false-certified rate 0.032. No
surface-only check flagged the gross views reliably (post hoc): a residual gate fixed before this test missed 10 of
them and a
multi-start check caught at most 7, because the wrong pose fitted the surface as well as the near-true one. On 200
fresh views (pre-registered), 60\mm\ views restored the certificates on their point estimates: coverage 0.947 (0.815
to 0.985), with 2.0\% of the 61.4\% certified target-cases above 5\mm\ (0.3 to 8.4\%). At 45\mm\ the secondary
prediction failed (coverage 0.844, 10.8\% false). Gross views fell from 28\% at 30\mm\ to 12\% at 45\mm\ and 2\% at
60\mm.

\subsection{When Is Surface Sensing Insufficient?}
\label{sec:res-q2}
\begin{figure*}[!t]
\centering
\includegraphics[width=\textwidth]{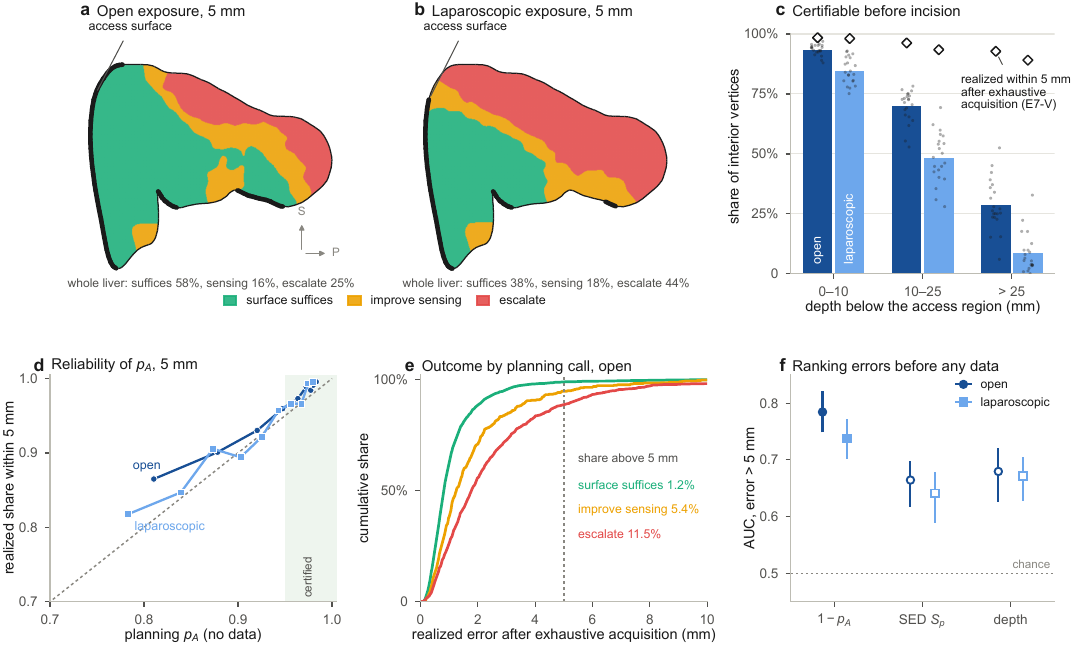}
\caption{Planning maps and their test against exhaustive acquisition (simulation only; independent neo-Hookean
simulator). (a, b) Call at 5\mm\ before any data on a sagittal section of the liver of Fig.~\ref{fig:concept}, under
open (a) and laparoscopic (b) access; thick line: access surface. (c) Share of interior vertices certifiable at 5\mm\
by depth (bars: mean over 21 livers; dots: livers); diamonds: share of test targets within 5\mm\ after exhaustive
acquisition. (d--f) Pre-registered test on 148 cases: (d) reliability of $p_A$ at 5\mm; (e) realized error by
planning call; (f) AUC for error above 5\mm: $1-p_A$ (filled), $S_p$ and depth (open), with 95\% anatomy-bootstrap
intervals; circles: open, squares: laparoscopic.}
\label{fig:planning}
\end{figure*}

Before any data (simulation only), the model marked 73\% of interior vertices certifiable at 5\mm\ under open access
with the whole exposure acquired (58 to 80\% per anatomy) and 85\% at the noise-free floor; laparoscopic access
lowered these to 46\% and 64\% (Fig.~\ref{fig:planning}a--c). Certifiability fell steeply with depth (open: 93, 70
and 29\% for 0--10, 10--25 and $>25$\mm). Tested against exhaustive acquisition of the 148 test cases
(pre-registered), the planning calls passed every criterion: the planning 95\% ellipsoid covered 0.966 (0.954 to
0.978) of realized errors; of the 2,847 target-cases marked ``surface suffices'', 1.2\% (0.7 to 1.7\%) exceeded
5\mm; and $1-p_A$ ranked errors above 5\mm\ with AUC 0.784, against 0.664 for SED (difference 0.120, 0.078 to 0.168)
and 0.680 for depth, still ranking them within depth bands (Fig.~\ref{fig:planning}d--f). Under laparoscopic access
every criterion would also have passed. Escalate targets exceeded 5\mm\ 9.6 times as often as ``surface suffices''
targets (11.5\% against 1.2\%), yet 88.5\% of them ended within 5\mm: the call says that the surface cannot certify
the target, not that registration will fail.

On real deformation (pre-registered), 1.1\% (0.0 to 2.6\%) of the target-cases called ``surface suffices'' for the
anterior exposure exceeded 5\mm\ after its exhaustive acquisition. Its anterior half left 25.5\% of target-cases at
the floor, and after exhaustive acquisition of that half none of the ``surface suffices'', 8.2\% of the ``improve
sensing'' and 44.5\% of the ``escalate'' target-cases exceeded 5\mm\ (base rate 12.9\%; AUC of $1-p_A$ 0.94). The
escalate targets lay far from the exposure, on the loaded side (Fig.~\ref{fig:exposure}a, b).

The model-error floor makes 3\mm\ uncertifiable: every interior level fitted from partial views exceeded the
1.07\mm\ bound (1.09 to 1.16\mm\ on the challenge, 1.53\mm\ in simulation). The floor is not purely irreducible,
however (pre-registered secondary, simulation only): fitted on the library's exhaustive acquisitions, the level was
0.737\mm\ and was preferred on the test set under open access (by 0.41 nats per target, 0.19 to 0.63), but not under
laparoscopic access. An isotropic interior term thus absorbs error that more surface data removes.

\subsection{What Should Be Measured Next?}
\label{sec:res-q3}
\emph{Another view (simulation only).} On the 148 test cases, goal-oriented acquisition had the lowest error over
six views, and both pre-registered contrasts excluded 0: coverage minus goal $+0.43$\mm\ (0.29 to 0.58) and SED minus
goal $+0.25$\mm\ (0.14 to 0.37) in mean target RMS error (Fig.~S3). Goal reached 2.58\mm\ at view 3, about what
coverage and random choice reached at view 6, and the certificates stayed calibrated (coverage 0.956; 48\% certified
at 5\mm\ with 2.5\% false). Predicted gains, however, ranked one step's candidate views only weakly (Spearman 0.27,
0.21 to 0.33, against a pre-registered 0.7), and 6 of 31 steps declared exhausted were false; the pre-registered
test failed. On truths drawn from the model itself the Spearman was also 0.28, so the threshold was out of reach,
but there realized gains matched predicted ones on average (ratio 1.16, 0.81 to 1.61) whereas on the simulator they
did not (0.22). Stopping when predicted gains run out is therefore unsafe under misspecification, whereas stopping by
certification was safe (post hoc): the false-certified rate at each target's first certification was 2.4\% (1.4 to
3.4), against 2.5\% at a fixed six views. On real phantoms, pooling more surface data within a state raised the
error while the model predicted a fall (pre-registered; failed); the likely cause (exploratory) is sensor noise correlated along
each swab path, which the model treats as white (Supplementary Section S4).

\emph{A better sensor (pre-registered; simulation only).} Lowering the sensor noise from 0.5 to 0.1\mm\ certified
62.6\% of the targets called ``improve sensing'' (12.7\% before; 60.3\% predicted at planning), with 5.5\% of these
certificates above 5\mm\ (3.3 to 7.9\%) and coverage 0.960, but their realized share within 5\mm\ did not change
(0.946 to 0.948), so the accuracy criterion failed. The sensor-limited part is defined against the model's own noise
budget: a better sensor delivered the certificates it predicted, not accuracy.

\emph{A subsurface landmark (pre-registered; challenge model of post hoc design; real deformation, simulated
localization).} One landmark placed to
certify the most targets kept the certificates valid on both phantom sources, on P2P on its point estimates:
coverage 0.943 (challenge) and 0.964 (P2P); of the newly certified target-cases, 2.1\% (0.9 to 3.6\%) and 3.7\% (0.6
to 15.9\%) exceeded 5\mm; and the share within 5\mm\ rose by 0.036 (0.024 to 0.051) and 0.018 (0.014 to 0.028)
(Fig.~S4). The prediction that this placement would also leave the most targets within 5\mm\ failed on P2P, where
measuring the most uncertain target removed more error. Landmarks did not rescue wrong rigid poses, and on P2P at 10\mm\ a
distant landmark nudged uncertified targets across the threshold, about half of them falsely (post hoc). With interior error
independent between points, a landmark 15 to 17\mm\ from an escalate target brought 97\% of such targets within
5\mm\ but certified almost none (post hoc). Under a correlated interior error fitted on the challenge, one landmark per
target certified 46.4\% of the target-cases that surface data could not certify (22.9\% under independent error),
with 1.0\% false, but the challenge's correlation length did not transfer to P2P, where coverage fell to 0.899 and the
pre-registered criterion failed (Supplementary Section S12).

\subsection{Limits of the Model: In Vivo Deformation}
\label{sec:res-invivo}
The pre-registered in vivo test failed (Fig.~S5). With the rigid pose from the visible clips, ball
errors averaged 48.2\mm\ (34.2 to 66.9), and the 95\% regions covered 0.872 of them, although the interior error
fitted on the other states reached the 30\mm\ bound of its search in 12 of 13 folds; no ball was certified at 3, 5
or 10\mm. With a surface-only pose, errors averaged 30.0\mm. Three causes lay outside the regime of the phantoms (post hoc). The deformation was about
five times larger and partly moved pieces of the liver as bodies: three rigid pieces per state halved the 18.6\mm\
of non-rigid ball motion. The clips moved with the tissue, 14 to 32\mm\ beyond the best rigid fit, so the pose fitted
to them was off by 7 to $170^\circ$. And the reconstruction covered a median 4.4\% of the surface, a median 40\mm\ from
the balls; even from the ideal pose, registration did not beat predicting no deformation (27.4 against 18.6\mm).
Calibration did not transfer: with every calibration carried over from the phantoms, the stereo surface was fitted to
a residual of 0.31 to 0.72\mm, yet 24.1\% of the balls were certified at 10\mm, 85.8\% of them falsely (post hoc). The
surface data carried one warning: empirical Bayes in the animal drove the discrepancy to the upper bound of its range.

\section{Discussion}
\label{sec:discussion}

\emph{What the certificates mean.} The floors are Bayes-risk statements under a stated model and prior: they say
when a tolerance cannot be certified from surface data through a given exposure, not that a patient's error must
exceed it. A certificate is a posterior probability under the model, not a frequentist guarantee, so the evidence
for using it is calibration and decision error rates on targets the model never saw, read against base rates: in
all five evaluations of Table~\ref{tab:baselines}, certified targets exceeded 5\mm\ two to six times less often than
targets overall. Conformal prediction offers a frequentist guarantee instead, but only for cases exchangeable with
its labelled library. The certificate also takes its interior error from such a library, and neither is protected
against a shift between library and patient. Conformal prediction is better seen as a way to tune the model's
threshold on a representative library; it does not split the uncertainty into actions.

\emph{Calibration and the rigid pose.} Empirical Bayes on surface data failed in ways the posterior could not see;
the protocol that worked fits only what surface evidence identifies and takes interior error from a library with
interior truth. The surface-identifiable parameters are best fitted on the cohort at hand (fitted on the other
phantom, the false-certified rate at 5\mm\ nearly tripled), and the sensor's error structure, not only its level,
decides whether acquiring more helps. A certificate is also conditional on the rigid pose: a small view of a smooth
organ can fit a wrong pose as well as the true one, and the certificate is then confidently wrong. Certification
therefore needs a first acquisition that fixes the pose (on these phantoms, a 60\mm\ view, about half of the
anterior surface), or a pose from tracked instruments or from landmarks registered before the surface (untested here);
planning-time indices of pose identifiability did little better than view size (post hoc; Supplementary Section S13).

\emph{Where the present model ends.} The in vivo test marks the scope of one linear elastic body with a rigid prior.
Pieces of the liver moving as bodies, landmarks moving with the tissue and a view of a few percent of the surface put
the targets tens of millimetres from anywhere the model could place them, and its posterior did not show it. The
method failed safely only because the interior error was calibrated in the animal; calibrated on phantoms, it
certified a fifth to a quarter of the targets at 10\mm, mostly falsely, after fitting the surface to under a
millimetre. Certificates should therefore not be issued in a new tissue domain before interior truth from that domain
exists, a discrepancy driven to the bound of its prior is a warning that needs no interior truth, and the in vivo
problem needs a pose that does not depend on moving landmarks and a load model in which pieces of the organ can move
as bodies.

\emph{How the calls would be used.} Before incision, the planning maps show which targets a planned exposure can
certify and which will need intraoperative ultrasound. During surgery every target carries a call after each
acquisition, with the next view chosen by expected target gain and acquisition stopped by certification (post hoc and
simulation only, to be confirmed on fresh data). One registration with its decomposition took about a minute on a
single CPU core without optimization.

\emph{Limitations.} No human data with subsurface ground truth were available; real-deformation results come from
phantoms and from one animal, in which the certificates failed. The P2P observations are simulated crops of real
deformed CT surfaces, most including the loaded posterior side; the challenge has four independent deformation
states and its v4 results are post hoc; and P2P has two phantoms, so their transfer is one transfer in each
direction. Acquisition, planning and sensor results are simulation only, on one third-party simulator with a
five-anatomy library, where the rigid offset was drawn from the model's own prior. The model is linear-Gaussian
around a single basin, with homogeneous linear elasticity and an isotropic interior error whose level depends on the
extent of acquisition. Escalation used phantom beads with simulated localization, not ultrasound images. We compared
against SED, simple and calibrated risk scores and conformal certificates, not against sampling or ensemble
posteriors, and the model-limited call was not tested against its action. No workflow or user study was done.

\section{Conclusion}
\label{sec:conclusion}
Target-level uncertainty in surface-driven navigation can be made computable, split into parts that each map to an
action, and calibrated, provided calibration follows an identifiability rule for what surface data can fix. On an
independent laboratory's phantoms the certificates met their pre-registered criteria on point estimates, with wide
intervals and a coverage of 0.81 in the most deformed state, and certified targets exceeded 5\mm\ less often
than the same number chosen by simple risk scores or certified by conformal thresholds set on another phantom (post
hoc). They failed when a small view left the rigid pose ambiguous, and views of about half the anterior surface
restored them. Before incision, the floors predicted which targets the surface could certify, in simulation and on real
phantom deformation; goal-oriented views beat strain-energy guidance, and a better sensor bought certificates but not
accuracy (simulation only); a subsurface landmark kept 5\mm\ certificates valid on phantom deformation with simulated
localization. In vivo, the pre-registered test failed. A per-target certificate, and the next step it recommends, can
therefore be trusted only where its interior model error has been calibrated on tissue like the tissue at hand, the
deformation lies within the model's regime and the first view fixes the rigid pose.

\section*{Acknowledgment}
The authors thank the organizers of the Image-to-Physical Liver Registration Sparse Data Challenge and the authors of
the P2P and DePoLL datasets for making their data available. This work was supported by Vanderbilt University's
Innovation Catalyst Fund; the funder had no role in the study design, analysis or interpretation, or in the decision
to submit. The authors declare no competing interests. During the preparation of this work the authors used Claude
(Anthropic) as an assistant for programming the analysis and figure scripts and for drafting and editing the text of
every section (Abstract, Sections I--V and the Supplementary Material). The research question, study design, methods, analyses and conclusions are the authors' own; the
authors checked every reported number and figure against the analysis outputs and every reference against its
publisher record, and take full responsibility for the content. No image was generated or altered by a generative
model. The datasets are public from their providers; the code, the time-stamped analysis plans and the analysis
outputs that the data licences allow us to share will be made public on acceptance and are available to reviewers on
request.

\bibliographystyle{IEEEtran}
\bibliography{refs}

\clearpage
\onecolumn
\renewcommand{\topfraction}{0.9}\renewcommand{\bottomfraction}{0.8}\renewcommand{\textfraction}{0.07}
\renewcommand{\floatpagefraction}{0.75}
\setcounter{topnumber}{4}\setcounter{bottomnumber}{4}\setcounter{totalnumber}{8}
\setcounter{section}{0}\setcounter{table}{0}\setcounter{figure}{0}\setcounter{equation}{0}
\renewcommand{\thesection}{S\arabic{section}}
\renewcommand{\thetable}{S\arabic{table}}
\renewcommand{\thefigure}{S\arabic{figure}}
\renewcommand{\theequation}{S\arabic{equation}}
\renewcommand{\theHsection}{S\arabic{section}}
\renewcommand{\theHtable}{S\arabic{table}}
\renewcommand{\theHfigure}{S\arabic{figure}}
\renewcommand{\theHequation}{S\arabic{equation}}
\renewcommand{\tablename}{Table}
\renewcommand{\figurename}{Figure}
\makeatletter   
\long\def\@makecaption#1#2{\vskip 4pt
  \setbox\@tempboxa\hbox{\small\textbf{#1:} #2}%
  \ifdim\wd\@tempboxa>\hsize {\small\textbf{#1:} #2\par}\else\hbox to\hsize{\hfil\box\@tempboxa\hfil}\fi
  \vskip 4pt}
\makeatother
\begin{center}{\Large Supplementary Material}\end{center}
Section~\ref{sec:s-protocols} gives every experiment's protocol, primary criteria and status, and
Section~\ref{sec:s-deviations} every deviation and disclosure.
Every result in Sections~\ref{sec:s-e3}--\ref{sec:s-e7v} is simulation only (P2P in-silico livers,
third-party neo-Hookean simulator), as is Section~\ref{sec:s-e9}. Sections~\ref{sec:s-challenge}--\ref{sec:s-p2p}
use real deformation of liver phantoms; Sections~\ref{sec:s-e8} and \ref{sec:s-e10} use real deformation with
simulated landmark localization (challenge model of post hoc design). Section~\ref{sec:s-e11e12} covers E11 (both
phantom sources, real; and simulation, labelled), E12 and E13 (real deformation, simulated anterior observation).
Section~\ref{sec:s-e14} covers E14 (in vivo deformation and real stereo-video surface of one porcine liver; clip
localization or coarse pose simulated). Section~\ref{sec:s-e15} covers E15 (post hoc; both phantom sources,
real, and simulation, labelled). Analyses marked post hoc were not in a plan fixed before the data were
analysed.

\FloatBarrier
\section{Experiments, plans and status}
\label{sec:s-protocols}

This section collects every experiment's protocol, primary criteria and status; the main text organizes the
evidence by question. Table~\ref{tab:s-evidence} lists every experiment in the order of the plans,
with its data and status. Pre-registered means that the
metrics and pass criteria were fixed in a time-stamped document before the test data were analysed;
these documents will be released with the code, and Section~S16 lists every deviation and
disclosure. Experiment numbers follow these plans; E5 and E6 of the
original plan were not run, and E8 to E15 were added to it. On the challenge, model v2 is the pre-registered model, v3 an intermediate
revision that failed on its first fold and was stopped, and v4 the final model under the identifiability
rule (post hoc). On P2P, protocol P refits the surface-identifiable parameters on 120 calibration crops and
carries $\sigma_{\mathrm{int}}$ over from the challenge; protocol F freezes every challenge value. Each
pre-registered plan defines a go/no-go decision, numbered as in that plan (E7-V's is go/no-go~3), that requires
all of its primary criteria: G1--G3 (E7-V),
H1--H3 (E8), B1--B3 (E9; S1--S3 in its plan), D0--D2 (E10; C0--C2 in its plan), Q1--Q3 (E12), V1--V2 (E13) and W1--W2 (E14) below. F1--F3 (arm F of
E7-V) and H4 (E8) are pre-registered secondary predictions.

\begin{table}[!htbp]
\centering
\caption{Experiments, data and status, in the order of the plans. Real = real deformation of phantoms (in E8 and E10 with simulated
landmark localization); in vivo = real deformation and real stereo-video surface of one porcine liver; Sim =
simulation only.}
\label{tab:s-evidence}
\scriptsize\setlength{\tabcolsep}{3pt}\begin{tabularx}{\textwidth}{@{}P{1.9cm}LP{2.6cm}P{2.3cm}L@{}}
\toprule
Experiment & Question & Data & Status & Outcome \\
\midrule
E1 (challenge) & Calibrated certificates? & Challenge, Real & Pre-registered (model v2) & Failed \\
E1 v4 & Same, under the identifiability rule & Challenge, Real & Post hoc & Coverage passes; 5\mm\ narrowly fails \\
P2P validation & Does v4's calibration rule transfer? & P2P in vitro, Real & Pre-registered & Passed \\
Identifiability & Why did EB fail? & Challenge, Real (surface only) & Post hoc diagnostics & EB runaway explained \\
E2 (pooling) & Does pooled data help as predicted? & Challenge, Real & Pre-registered; diagnosis exploratory & Failed; likely cause identified \\
E3 & Does goal-oriented acquisition win? & P2P in silico, Sim & Pre-registered & Passed \\
E4 & Are predicted gains real? Stop when? & P2P in silico, Sim & Pre-registered & Failed \\
E4 control & Is E4's criterion reachable? & Model truth, Sim & Post hoc & Not reachable \\
Certification stopping & Is optional stopping safe? & P2P in silico, Sim & Post hoc & Safe \\
E7 & Planning-time maps & P2P in silico, Sim & Descriptive & --- \\
E7-V & Are planning calls right? & P2P in silico, Sim & Pre-registered & Passed \\
E7-V arm F & Is 3\mm\ certifiable at full access? & P2P in silico, Sim & Pre-registered secondary & Passed (open only) \\
E8 & Does escalation keep certificates valid? & Challenge (v4) and P2P, Real & Pre-registered & Passed on both (P2P on point estimates) \\
E8, H4 & Does goal placement beat others? & Challenge (v4) and P2P, Real & Pre-registered prediction & Held on challenge; failed on P2P \\
E8 per target & Can one target be rescued? & Challenge (v4), Real & Post hoc & Accurate, rarely certified \\
E9 & Does a better sensor deliver? & P2P in silico, Sim & Pre-registered & Failed (accuracy) \\
E10 & Does correlated interior error help escalation? & Challenge (v4) and P2P, Real & Pre-registered & Passed on challenge; failed on P2P (coverage 0.899) \\
E11 & Do calibrated simple scores certify as well? & Challenge and P2P, Real; E7-V, Sim & Post hoc, specified before computation & Model certified more in 4 of 5 evaluations \\
E12 & Do certificates and planning calls hold through an anterior exposure? & P2P in vitro, Real (simulated anterior views) & Pre-registered & Failed (partial views; rigid-pose ambiguity); planning calls held \\
E13 & How large must a view be? & P2P in vitro, Real (simulated anterior views) & Pre-registered & Passed at 60\mm; 45\mm\ secondary failed \\
E14 & Do certificates hold in vivo? & DePoLL, in vivo (pose from simulated clip localization) & Pre-registered & Failed (coverage 0.872; nothing certified) \\
E15 part A & Calibrated on the other phantom only? & P2P in vitro, Real & Post hoc, specified before computation & Within limits; 5\mm\ false rate 3.6\% (protocol P: 1.3\%) \\
E15 part B & Do conformal certificates do better? & P2P in vitro and challenge, Real; E7-V, Sim & Post hoc, specified before computation & Pooled over folds, certified more only with labels from the same simulator (Sim) \\
\bottomrule
\end{tabularx}
\end{table}

\emph{E1 and the P2P validation} evaluate certificates from the data as acquired. Metrics: coverage of the
95\% region (ellipsoid, or highest-density region of the mixture) by the realized error; the false-certified
rate (share of certified target-cases whose error exceeds $\tau$) at each $\tau$; a reliability diagram
of $p_t$; and the area under the receiver operating characteristic curve (AUC) of $1-p_t$ for error
above 5\mm, against the AUC of
$S_p$. Pass criteria: coverage in $[0.90,0.98]$; false-certified rate at most $\alpha+0.02=0.07$; AUC at
least that of SED. On the challenge, hyperparameters and $\sigma_{\mathrm{int}}$ are fitted
leave-one-state-out. For P2P, the surface-identifiable parameters were fitted on the 120 calibration crops
and $\sigma_{\mathrm{int}}=1.128$\mm\ was carried over from the challenge (the mean of its four folds), as
pre-registered; a secondary protocol froze every challenge hyperparameter.

\emph{E2} pools the challenge's datasets within each deformation state in random orders (10 per state) and compares
the predicted with the realized reduction of target error. Pass: Spearman correlation of predicted against realized
reduction above 0.6, and the realized RMS error with all 28 datasets pooled within the bootstrap interval of its
prediction.

\emph{E3} runs six views per case under each policy, with each candidate's data fixed per case so that all
policies see identical data. Primary metric: the area under the target-RMS-versus-views curve (mean RMS over
views 1 to 6). Pass: the goal policy has the lowest mean area, and the 95\% intervals of
(coverage $-$ goal) and (SED $-$ goal) both lie above 0.

\emph{E4} uses 48 test cases (three deformations per anatomy). At every step of the goal trajectory, every
remaining candidate is acquired and registered counterfactually. Pass: mean within-step Spearman
correlation of predicted against realized gain above 0.7, and a false-exhaustion rate below 5\%, where a
step declared exhausted (best predicted RMS drop below 0.1\mm) is false if some candidate's realized drop
exceeds 0.5\mm. Post hoc, the same pipeline was run on truths drawn from the model itself (5 library
anatomies $\times$ 4 draws).

\emph{E7 and E7-V.} E7 computed planning maps for all 21 anatomies under both exposures with the primary
model, including its rigid prior (2\mm, $1^\circ$). E7-V tests the
planning calls against exhaustive acquisition, with the primary model frozen. For each test case and
exposure: (i) planning prediction at $\theta=0$ (no data), giving $C_A$ and $C_F$ at every interior vertex;
(ii) exhaustive acquisition, one simulated view of every access triangle, registered with the global
search, giving the realized error and $C_S$; (iii) SED's $S_p$ computed from the exhaustive data. Primary
analysis (open exposure, $\tau=5$\mm, the 30 targets per case; go/no-go~3 requires all three):
G1, coverage of the planning-time 95\% ellipsoid ($C_A$) by the realized error, in $[0.90,0.98]$;
G2, among ``surface suffices'' targets, the share with realized error above 5\mm, at most 0.07;
G3, AUC of $1-p_A$ for realized error above 5\mm\ at least that of $S_p$. Secondary analyses include the
laparoscopic exposure, decision-by-outcome tables at 3, 5 and 10\mm, the predicted against realized
certifiable fraction over every interior vertex, and the exposure contrast. A secondary arm F, added after
the library pilot and before any test case, repeats the analyses with an interior error level
$\sigma_{\mathrm{int,full}}=0.737$\mm\ fitted on the library at full access, and tests three predictions: F1,
the realized exhaustive errors have a higher mean log predictive density under $\sigma_{\mathrm{int,full}}$
than under $\sigma_{\mathrm{int}}$ (anatomy-bootstrap interval above 0); F2, G1 to G3 still pass under it; F3, at $\tau=3$\mm\ under
$\sigma_{\mathrm{int,full}}$, at most 7\% of ``surface suffices'' targets exceed 3\mm. The plan was marked
final before any test case ran.

\emph{E8 (escalation).} On both phantom sources, the surface registration is reproduced exactly as
evaluated above (challenge: model v4; P2P: protocol P), and one to three landmarks are then added (Section~II-D of the main text). The candidate sites are the targets, the only points with ground truth, and a
landmark's measurement is its CT position plus noise ($s_{\mathrm{loc}}=1$\mm\ per axis; 2\mm\ secondary).
The deformation is real and the localization is simulated. Every target except the landmarks is evaluated.
Primary analysis (each source; goal placement, one landmark, $\tau=5$\mm; go/no-go~8 requires all three):
H1, coverage of the 95\% region after escalation in $[0.90,0.98]$; H2, among targets newly certified by the
landmark, at most 7\% with error above 5\mm; H3, the realized share within 5\mm\ increases (interval above
0). A pre-registered prediction, H4, is that goal placement yields a higher realized share within 5\mm\
than measuring the most uncertain target and than random placement. The challenge model is post hoc, so its
E8 results carry that label; the escalation outcome had not been computed for either source when the plan
was fixed.

\emph{E9 (better sensing; simulation only).} The same 148 test cases, targets and open exposure as E7-V, with
the sensor's white noise lowered from 0.5 to 0.1\mm\ per raw point and the model told so. The simulated raw
points are drawn from the same random stream as E7-V, so only the noise differs (paired design). Planning
categories come from E7-V at 0.5\mm. Primary analysis ($\tau=5$\mm; go/no-go~9 requires all three): B1,
coverage of the 95\% ellipsoid after exhaustive acquisition at 0.1\mm\ in $[0.90,0.98]$; B2, among targets
called ``improve sensing'' and certified at 0.1\mm, at most 7\% above 5\mm; B3, the realized share within
5\mm\ of the ``improve sensing'' targets increases from 0.5 to 0.1\mm\ (interval above 0).

\emph{E10 (correlated interior error).} Added after E8, whose post hoc per-target analysis showed the
independent interior error to be conservative; the plan was fixed before any E10 run. Real deformation with
simulated landmark localization ($s_{\mathrm{loc}}=1$\mm), challenge model v4 of post hoc design, P2P
protocol P. On the challenge, the kernel and $\ell$ were fitted leave one
state out on the training states' surface-only target errors (Section~II-D of the main text); P2P received
the kernel chosen in most folds and the mean of its fold lengths, unchanged. Both sources' joint posteriors
were recomputed and reproduced the stored surface-only errors exactly. For every target not certified by
surface data at 5\mm, one and then two landmarks were placed for that target under the independent and the
correlated model, with the same simulated measurement for the same landmark. Primary analysis (each source;
go/no-go~10 requires all three): D0, the held-out joint log density per target of the surface-only errors is
higher under the correlated model (interval above 0); D1, at most 7\% of the target-cases certified after
their landmark exceed 5\mm; D2, coverage of the 95\% region over all these target-cases after the landmark
in $[0.90,0.98]$.

\emph{E11 (calibrated risk scores).} Each simple score ($S_p$, distance to the nearest data point, depth) was
given an isotonic calibration of the probability that the error is within $\tau$, fitted on the interior truth the
evaluation's own model was allowed to use, and certified a target-case when that probability reached 0.95. The
plan was fixed before computation but after every input had been seen, so E11 is post hoc.

\emph{E12 (real deformation through an anterior exposure).} The released P2P crops include the loaded posterior
side and carry no sensor noise. E12 re-observes the same real deformations as a clinical exposure would: only the
anterior surface (outward normal pointing up in the CT frame), or its anterior half, from the union of the
released crops, with 0.5\mm\ white sensor noise, a rigid offset from the model's rigid prior and iterative closest
point (ICP) registration of the observation alone, as in protocol P; the model was frozen at protocol P. Before any data, planning calls were
computed for both exposures; each exposure was then acquired exhaustively (three noise and pose draws per state),
and 25 partial views per state (30\mm-radius patches of the anterior surface) were registered. Primary analysis
($\tau=5$\mm; go/no-go~12 requires all three): Q1, among target-cases called ``surface suffices'' for the anterior
exposure, at most 7\% exceed 5\mm\ after its exhaustive acquisition; Q2, coverage of the 95\% region over the
partial views in $[0.90,0.98]$; Q3, their false-certified rate at 5\mm\ at most 0.07. The plan was fixed before
any E12 registration.

\emph{E13 (view size).} Added after E12 and fixed before any E13 view was generated: 200 fresh partial anterior views
of the same deformations, 25 per state at 45\mm\ and at 60\mm\ radius, everything else as in E12. Primary analysis
(60\mm\ views, $\tau=5$\mm; go/no-go~13 requires both): V1, coverage of the 95\% region in $[0.90,0.98]$; V2,
false-certified rate at most 0.07. Secondary: the same at 45\mm, the share of gross views by radius, and the residual
gate of the P2P analysis.

\emph{E14 (in vivo).} Fixed before any target error was computed; one state was used beforehand to check the
pipeline (model size, timing, surface residuals, convergence). The observation is the stereo-video reconstruction
within 15\mm\ of the preoperative surface after the initial pose, averaged in 3\mm\ voxels, registered as on P2P
with at most 150 iterations. Two arms set the rigid pose. In arm L (primary), the clips visible in the video (within
5\mm\ of the reconstruction) are localized with 1\mm\ noise per axis, simulated from their CT positions, and the
reference clips are fitted rigidly to them; the rigid prior is 2\mm\ and $1^\circ$. In arm S, a coarse pose is drawn
from the 10\mm, $5^\circ$ prior around the marker-based fit and refined by the registration. Following the
identifiability rule, the surface-identifiable parameters were fitted by empirical Bayes on the 13 surfaces (surface
data only), and $\sigma_{\mathrm{int}}$ leave one state out on the other states' ball errors; $\sigma_{\mathrm{int}}
=1.128$\mm\ carried from the challenge was a secondary analysis. Primary analysis (arm L; go/no-go~14 requires both):
W1, coverage of the 95\% region in $[0.90,0.98]$; W2, false-certified rate at 10\mm\ at most 0.07, evaluable if at
least 1\% of the ball-states are certified. Pre-registered predictions: arm S fails W1, and $1-p_t$ ranks errors above
5 and 10\mm\ better than $S_p$. Intervals: 2000 bootstrap resamples of the 13 states.

\emph{E15 (held-out calibration and conformal baselines).} Added at the end of the study and specified before
computation, so post hoc. Part A repeats the P2P validation with the surface calibration fitted on the other
phantom only. For each held-out phantom, protocol P's rule ran on the other phantom's 60 calibration crops, and
the held-out phantom's 340 test crops were registered with the result. No test crop's state or phantom therefore
entered its calibration; everything else was as in protocol P. Part B compares the certificate, which uses interior
ground truth only through terms fitted on a calibration library and none from the evaluation
cases, with two split-conformal certificates calibrated on labelled errors of cases closer to them:
\begin{itemize}
\item C1 takes the conformal 95\% quantile of the target error over the labelled target-cases. It certifies
  every held-out target-case if that radius is within $\tau$, and none otherwise.
\item C2 conformalizes the model. It replaces the 0.95 threshold on $p_t$ by the conformal 95\% quantile of
  $u=\Pr_{\mathrm{model}}(\lVert E\rVert\le\lVert e\rVert)$, the probability-integral transform of the
  labelled errors under each target's posterior.
\end{itemize}
The labelled target-cases came from the other phantom or the other three states (P2P, protocol P outputs), from
the other three states (challenge, model v4), or from the library (E7-V open planning, simulation only). The last
split is random by anatomy: calibration and evaluation anatomies are disjoint and come from the same simulator.
Target-cases within a case are not independent, so validity is assessed empirically rather than assumed. For all
three methods, coverage is that of the ball each one
reports at 95\%. Part B's intervals come from 2000 resamples of crops, datasets or cases within the calibration
and held-out sets, so they include the variability of the thresholds.

\emph{Further protocol details.} The in-silico load support was chosen by a rule fixed before any whole-support
library result existed (a posterior-support library pilot had motivated it): the support with the higher library
interior log score was primary, which selected bumps on the whole surface over the posterior support. Three
interval exceptions: the library intervals of $\sigma_{\mathrm{int,full}}$ (500 resamples over the 5 library
anatomies), the predicted pooled error in E2 (5000 resamples over states only), and E15 part B (resamples of
crops, datasets or cases within the calibration and held-out sets, above). Planning maps took a median of
23\,s per in-silico liver in the first E7 run and 38\,s in the rerun on a shared machine. In E14, 4 of the 26
primary registrations stalled before meeting the convergence test and were included as planned.

\FloatBarrier
\section{Implementation details}
\label{sec:s-impl}

\emph{Finite elements and load basis.} Quadratic tetrahedra, $\nu=0.45$. On the challenge liver
($h=8$\mm, 390k degrees of freedom) factorization took 10\,s and each bump mode 0.11\,s (378 modes, about
1\,min); at $h=6$\mm\ (714k degrees of freedom) these were 40\,s and 0.28\,s (about 2.6\,min). The two meshes
gave target responses within 0.65\% RMS, so $h=8$\mm\ was used; an $h=5$\mm\ mesh exceeded 19\,GB of memory and
was not used. For the P2P phantoms, about half the linear size of the challenge liver, $h=6$\mm\ was used;
against $h=4$\mm\ the mode values agreed within 0.8 to 1.4\% RMS at the markers. Bumps have width 12\mm\ on
control points 15\mm\ apart.

\emph{Noise model.} Observations are 3\mm\ voxel averages of raw points (area $A_0=9$\,mm$^2$). The white
sensor and rough model-error variances are defined per unit area, so virtual whole-access samples carry
their own surface area. The sensor variance of a voxel mean is $\sigma_s^2/n^{\gamma}$ for $n$ raw points;
$\gamma=0$ (error shared within a voxel) was chosen by surface evidence on the challenge (training evidence
$-71{,}494$ against $-72{,}278$ for $\gamma=1$ after one round) and used throughout. The smooth discrepancy
is a finite basis of Gaussian features on the surface (5\mm\ spacing for P2P), normalized to unit mean
marginal variance.

\emph{Registration.} Levenberg--Marquardt in the prior metric with closest points re-linearized at every
trial step; a step is accepted only if the true MAP objective does not increase. Three searches (plain;
noise annealing with covariance multipliers 100, 30, 10, 3, 1; prior continuation with bump standard
deviation multipliers 0.01, 0.1, 0.3, 1, rigid first) are run and the lowest objective kept. On synthetic
data generated exactly on a model surface (28 registrations), the plain search alone ended with objectives
2 to 300 times the truth's and a mean target error of 2.75\mm\ (worst 5.96\mm); continuation gave 1.63\mm\
and annealing 1.86\mm, against 1.41\mm\ when started at the truth.

\emph{Software checks.} Unit tests cover the exact P2 mass matrix, closest points against brute force, the
tolerance probability against the $\chi^2$ distribution, positive semidefiniteness of every part of the
decomposition, agreement of the dense and low-rank (Woodbury) posteriors and evidences, the analytic
evidence gradient against finite differences, and agreement of the goal score with direct Gaussian
conditioning.

\emph{Sampling invariance.} Because both white terms are defined per unit area, the information of densely
sampled surface converges to an integral: on the challenge liver, the floor's median target standard deviation was
1.53, 1.49 and 1.49\mm\ at 1, 4 and 9 virtual samples per access triangle, whereas an independent-noise model fell
from 1.22 to 0.71\mm\ when the sampling doubled.

\FloatBarrier
\section{Sparse Data Challenge: certificates (real phantom data)}
\label{sec:s-challenge}

\emph{Pre-registered analysis (model v2).} Shared hyperparameters by empirical Bayes, leave one state out
(Table~\ref{tab:s-v2fit}). E1 failed (Table~\ref{tab:s-e1}). Its secondary variants failed too: the
data-aware scale (T) had coverage 0.64, and the robust family (R) certified 7.7\% of targets at 5\mm\ with a
false-certified rate of 0.29. Mean target error was 4.44\mm\ against 5.53\mm\ for rigid ICP.

\begin{table}[!htbp]
\centering
\caption{Model v2 hyperparameters, leave one state out (surface data only).}
\label{tab:s-v2fit}
\small\begin{tabular}{@{}llllll@{}}
\toprule
Held out & $s$ & $\sigma_s$ & $\sigma_w$ & $\sigma_m$ & $\ell_m$ \\
\midrule
A & 7.42 & 1.01 & 0.36 & 1.71 & 13.6 \\
B & 7.10 & 1.00 & 0.38 & 1.77 & 14.1 \\
C & 6.73 & 1.02 & 0.39 & 1.56 & 13.5 \\
D & 6.87 & 1.01 & 0.41 & 1.44 & 13.0 \\
\bottomrule
\end{tabular}
\end{table}

\begin{table}[!htbp]
\centering
\caption{E1 on the challenge. v2: pre-registered; v4: post hoc. FC = false-certified rate (share
certified).}
\label{tab:s-e1}
\small\begin{tabular}{@{}lll@{}}
\toprule
Criterion & v2 & v4 \\
\midrule
Coverage in $[0.90,0.98]$ & 0.80 (0.77, 0.84) & 0.937 (0.918, 0.954) \\
FC 3\mm\ $\le0.07$ & 0.79 (1.8\%) & none certified \\
FC 5\mm\ $\le0.07$ & 0.28 (27\%) & 0.082 (0.059, 0.108); 28\% \\
FC 10\mm\ $\le0.07$ & 0.017 (69\%) & 0.005 (0.003, 0.009); 73\% \\
AUC ours / SED, 5\mm & 0.60 / 0.53 & 0.73 / 0.62 \\
\bottomrule
\end{tabular}
\end{table}

\emph{Model v4 (post hoc).} White-only noise profiles per acquisition ($\sigma_s\in\{0.1,0.5,1,1.5\}$\mm,
mixture weights by EB), shared discrepancy with $\ell_m\le12$\mm, $\gamma=0$, and $\sigma_{\mathrm{int}}$
fitted per fold on the training states' targets. Across folds: $s$ 6.93 to 7.48\mm; $\sigma_w$ at its
0.02\mm\ floor; $\sigma_m$ 0.27 to 0.48\mm; $\ell_m$ at its 12\mm\ cap; the noise-free profile received
exactly the noise-free share of training acquisitions (0.25) without the noise flag being an input.
$\sigma_{\mathrm{int}}$ was 1.16, 1.16, 1.10 and 1.09\mm\ for held-out states A to D, raising training
coverage from 0.78--0.80 to 0.94.

\emph{v4 by noise class and state (exploratory).} Noise-free datasets: coverage 0.98, false-certified
0.015 at 5\mm\ and 0.001 at 10\mm, 37\% certified at 5\mm, AUC 0.80 against 0.76, mean error 2.60\mm. Noisy
datasets: 0.92, 0.114, 0.007, 25\%, 0.71 against 0.61, 4.12\mm. Coverage by state A to D was 0.95, 0.95,
0.92 and 0.93; the 5\mm\ false-certified rate 0.076, 0.061, 0.088 and 0.101; AUC beat SED in every state.
Variant T met the 5\mm\ limit (0.069) but missed at 3\mm\ (0.10); variant R gave 0.059 at 5\mm\ with 16\%
certified.

\emph{Reliability shape.} At $\tau=5$\mm, v4 is conservative at low and middle $p_t$ (predicted 0.35,
observed 0.64) and slightly overconfident at the top (predicted 0.97, observed 0.91). One isotropic
$\sigma_{\mathrm{int}}$ cannot correct both ends.

\emph{Decomposition.} Median 95\% radius under v4: prior 35.7\mm, current data 8.8\mm, whole access
4.6\mm, floor 3.3\mm. Share of predicted target variance: floor 23\%, sensor-limited 24\%,
acquisition-limited 54\%. Actual error did not track data extent (Spearman $-0.02$), reproducing the
challenge's null result, but the model predicted that it should ($-0.63$): it overrates extra coverage.

\FloatBarrier
\section{Pooling patterns within a deformation state (E2; real phantom data)}
\label{sec:s-e2}

\emph{Pre-registered (v2).} Within each state, datasets were added one at a time in 10 random orders.
Spearman of predicted against realized reduction was 0.12 (pass $>0.6$); with all 28 pooled the error was
22.3\mm\ against a predicted 3.25\mm\ (3.01 to 3.49). Both criteria failed.

\emph{Under v4 (post hoc).} Spearman 0.28; pooled 5.92\mm\ against a predicted 3.64\mm\ (3.51 to 3.74).
Both criteria failed (Table~\ref{tab:s-e2}).

\begin{table}[!htbp]
\centering
\caption{E2 under v4 (post hoc): RMS target error (mm).}
\label{tab:s-e2}
\small\begin{tabular}{@{}llllll@{}}
\toprule
State & 1 dataset & 28 pooled & Predicted, 28 & Whole access & Floor \\
\midrule
A & 3.84 & 6.19 & 3.66 & 3.36 & 2.31 \\
B & 4.26 & 7.39 & 3.77 & 3.39 & 2.34 \\
C & 4.65 & 5.38 & 3.66 & 3.30 & 2.27 \\
D & 4.48 & 4.72 & 3.46 & 3.18 & 2.20 \\
\bottomrule
\end{tabular}
\end{table}

\emph{Diagnosis (exploratory).} The noisy data are unbiased (per-dataset mean signed offset $-0.01$ to
$+0.07$\mm). Pooling steps that add noise-free datasets lowered the error by 0.44\mm\ on average; steps that
add noisy datasets raised it by 0.21\mm. Re-running the same orders with the noise removed (each noisy point
projected onto the noise-free surface), and with independent white noise of 1\mm, separates the causes
(Table~\ref{tab:s-denoise}). With the noise removed, pooling plateaus near the predicted whole-access level;
white noise of the same size pools almost as well. The likely cause (exploratory) is the structure of the challenge noise,
correlated along each swab path, which the model treats as white per voxel.

\begin{table}[!htbp]
\centering
\caption{Mean RMS target error (mm) over 16 orders, by number of pooled datasets (exploratory).}
\label{tab:s-denoise}
\small\begin{tabular}{@{}lllll@{}}
\toprule
Noise in the pooled patterns & 1 & 4 & 12 & 28 \\
\midrule
The challenge's own & 4.28 & 3.88 & 4.42 & 5.81 \\
Removed (projected) & 4.27 & 3.38 & 3.03 & 3.16 \\
Independent white, 1\mm & 4.40 & 3.41 & 3.19 & 3.28 \\
\bottomrule
\end{tabular}
\end{table}

\emph{A corrected claim.} An earlier analysis concluded that the challenge noise was shared between
acquisitions. It paired points of different datasets less than 1.5\mm\ apart in 3D, a selection that
forces their normal offsets to agree. Pairing instead by distance between foot points on the noise-free
surface gives between-dataset correlations of 0.05 to 0.11 and within-dataset correlations of 0.38 to 0.52
for pairs under 0.75\mm\ apart, with a noise level of 0.97 to 1.00\mm\ per point. The noise is nearly
independent between acquisitions. The lesson: a pair or neighbourhood selection must not depend on the
quantity being correlated.

\FloatBarrier
\section{Identifiability diagnostics (surface data only; real phantom data unless labelled)}
\label{sec:s-ident}

\begin{figure}[!htbp]
\centering
\includegraphics[width=3.6in]{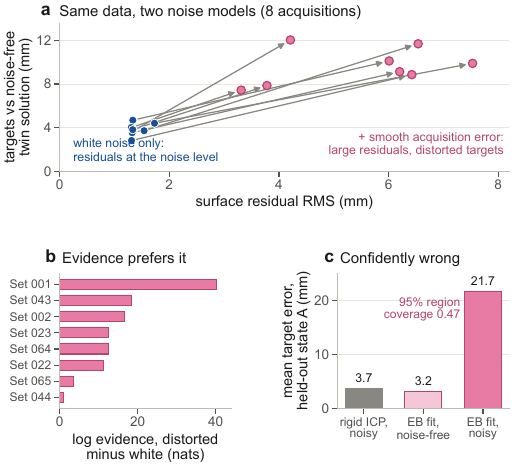}
\caption{Identifiability (real phantom data, Sparse Data Challenge; post hoc diagnostics). (a) Twin-basin
test, surface data only: each of 8 noisy acquisitions registered with white noise only (navy) and with an added smooth
acquisition-error term (fixed test values: 2.5\mm, correlation length 55\mm; pink); arrows join the two solutions of
one acquisition. Horizontal: surface residual RMS; vertical: RMS distance of the predicted targets from the solution
on the same state's noise-free twin acquisition. (b) The Laplace evidence prefers the distorted solution in every
acquisition (1.1 to 40.3 nats). (c) Outcome of empirical Bayes (EB) with the long-range error terms free, first fold
(held-out state A; 21 noisy and 7 noise-free datasets): mean target error, against rigid ICP on the noisy datasets;
coverage of the 95\% region on the noisy datasets was 0.47.}
\label{fig:s-ident}
\end{figure}

Fig.~\ref{fig:s-ident} summarizes the twin-basin test and the run-away fit; the paragraphs below give the full diagnosis.

\emph{Not the load prior.} Correlating bump amplitudes over 15 to 90\mm\ lowered the evidence of the
noise-free acquisitions at every length tried. At fixed linearizations, noise-free acquisitions alone want
almost no smooth discrepancy ($\sigma_m\approx0.14$\mm, $\ell_m\approx11$\mm).

\emph{Not the data.} Noisy points mapped into a noise-free set's frame of the same state lie 1.4 to 2.1\mm\
RMS from that set's registered surface (1.1 to 1.5\mm\ near its points), with a signed mean of $-0.35$ to
$+0.33$\mm.

\emph{The long-range error terms.} Table~\ref{tab:s-twin}. Under the final run-away fit, the posterior
mean on noise-free acquisitions was about $-5$\mm\ of shared discrepancy plus about $+4$\mm\ of acquisition
error, both nearly constant, which cancel: the two smooth terms are also confounded with each other.

\begin{table}[!htbp]
\centering
\caption{Twin-basin test: 8 noisy acquisitions, registered from the multi-start and from the noise-free
twin's solution.}
\label{tab:s-twin}
\footnotesize\setlength{\tabcolsep}{4pt}\begin{tabularx}{\textwidth}{@{}LP{2.2cm}P{2.6cm}P{1.6cm}@{}}
\toprule
Noise model & Residual RMS & Targets vs twin (RMS) & Same basin \\
\midrule
White only (1\mm) & 1.3--1.7\mm & 2.8--4.7\mm & yes \\
Plus smooth error (2.5\mm, $\ell_a$ 55\mm) & 3.3--7.5\mm & 7.4--12.0\mm & yes, distorted \\
\bottomrule
\end{tabularx}
\end{table}

\emph{The rule in another setting (simulation only).} On the in-silico library (Section~II-E of the main text), surface evidence
again preferred a larger discrepancy than interior truth: $\sigma_m=0.77$\mm\ by evidence against 0.4\mm\ by
interior score for the primary support. In an early design with smaller views, evidence drove $\sigma_m$ to
2.77\mm. With that value, target RMS rose with views (3.45 to 4.20\mm\ over four views, white sensor, 10
library cases), whereas $\sigma_m=0.4$\mm\ gave a fall (3.12 to 2.50\mm).

\FloatBarrier
\section{P2P in vitro validation (real deformation, simulated observation)}
\label{sec:s-p2p}

\begin{figure}[!htbp]
\centering
\includegraphics[width=\textwidth]{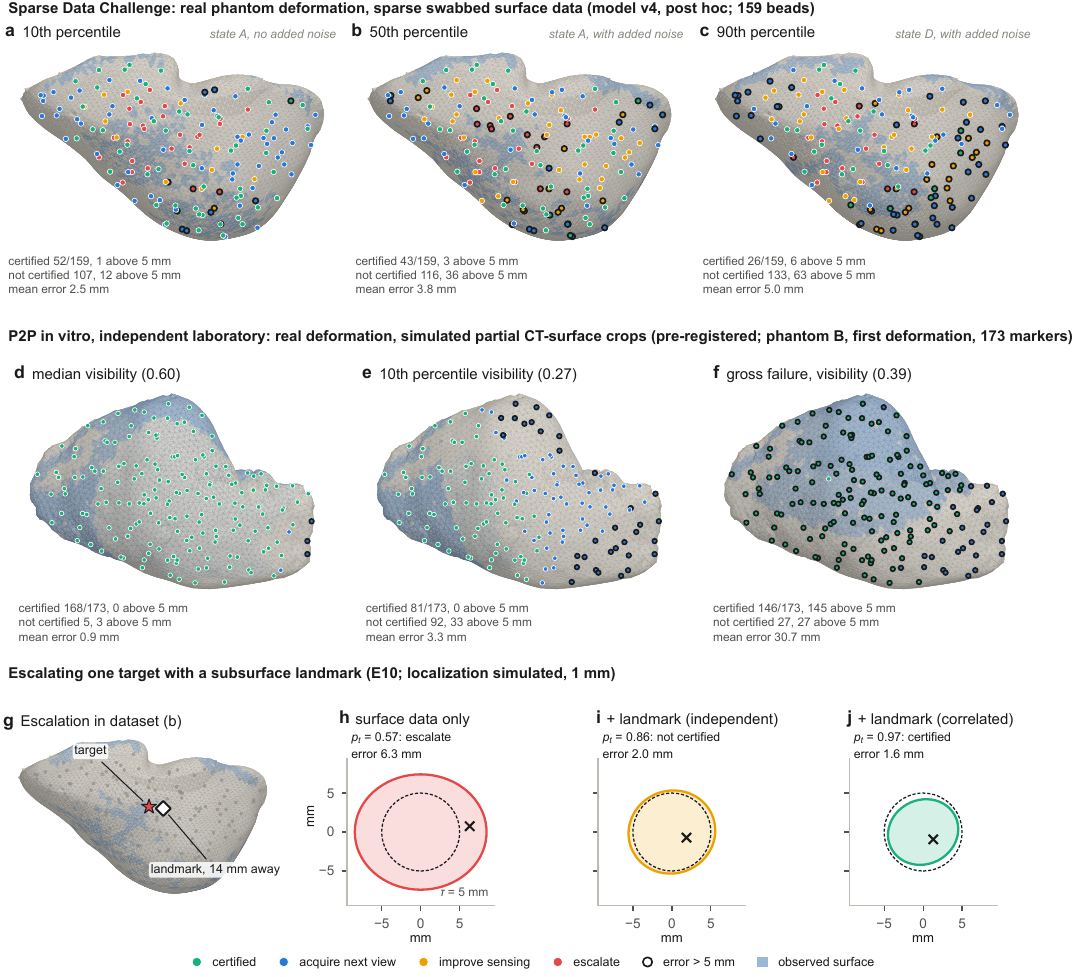}
\caption{Per-target calls on individual cases of real phantom deformation. Colour: call at $\tau=5$\mm\
from the surface data; black outline: realized error above 5\mm; blue-grey: observed surface (within 3\mm\ of a data
point). (a--c) Sparse Data Challenge, model v4 (post hoc): the datasets at the 10th, 50th and 90th percentile of mean
target error over all 112. (d--f) P2P in vitro, protocol P (pre-registered), phantom B in its first deformation (173
markers); observations are simulated crops of the deformed CT surface: the test crop at median visibility, the crop at
the 10th percentile of visibility, and one of this state's two gross failures, in which the crop-only rigid alignment
fell into a wrong basin: 146 of 173 targets were certified, 145 of them wrongly. (g--j) Escalation (E10; landmark
localization simulated, 1\mm\ per axis) of one target of dataset (b), chosen as the one with the largest surface-only
error among its escalate targets that one landmark certified under correlated interior error. (g) The target and its
landmark, another bead 14\mm\ away. (h--j) In-plane 95\% regions (plane of largest surface-only uncertainty) before
the landmark and after it under independent and under correlated interior error, with the same simulated measurement;
colour: escalate (red), not certified (amber), certified (green); cross: realized error; dashed: $\tau$.}
\label{fig:s-cases}
\end{figure}

Fig.~\ref{fig:s-cases} shows the per-target calls on individual cases from both phantom sources, including one of the wrong-basin failures discussed below, and one escalation to a landmark (Sections~\ref{sec:s-e8} and \ref{sec:s-e10}).

\emph{Data.} Phantom A (53 markers; states 1 and 2) and phantom B (173 and 176 markers segmented; states 4
and 5). Non-rigid marker displacement after a marker Procrustes fit: mean 3.5, 5.3, 2.0 and 1.3\mm, maximum
14.3, 16.2, 8.9 and 7.9\mm. Markers lie mostly in the posterior half, with median depth about 1.7 to
1.9\mm.

\emph{Model.} The surface is a screened Poisson reconstruction of the preoperative points remeshed at
3\mm\ (median fit 0.17 to 0.23\mm). Bumps sit on the posterior side (outward normal $z<-0.5$, 36 to 37\% of
the surface; 111 to 114 modes per state), with rigid prior 10\mm\ and $5^\circ$. Initial pose: P2P's copy
transform is undone, the union of a state's crops is aligned to the preoperative surface by trimmed ICP, a
random rigid offset is drawn from the rigid prior, and the crop alone is aligned by trimmed ICP.

\emph{Calibration on 120 crops (surface only).} $s=2.93$\mm\ (challenge 7.13), $\sigma_m=0.79$\mm\ (0.40),
$\ell_m$ at its 12\mm\ cap, $\sigma_w$ at its 0.02\mm\ floor, all weight on the 0.5\mm\ sensor profile. The
evidence settled in three rounds.

\emph{Secondary variants.} T: coverage 0.930; at 3\mm\ it certified 60\% with a false-certified rate of
0.014, but its scale can shrink the covariance below the $\sigma_{\mathrm{int}}$ floor, so its 3\mm\
certificates bypass the model-error floor (noted, not recommended). R: 0.007 at 5\mm\ with 76\% certified.

\emph{By stratum.} Table~\ref{tab:s-p2p} gives coverage, false-certified rates and AUCs by state and
visibility tertile.

\emph{Decomposition.} Share of predicted target variance: floor 52\%, sensor-limited 9\%,
acquisition-limited 39\%.

\begin{table}[!htbp]
\centering
\caption{P2P in vitro, protocol P, by stratum (descriptive). FC = false-certified rate.}
\label{tab:s-p2p}
\footnotesize\setlength{\tabcolsep}{4pt}\begin{tabularx}{\textwidth}{@{}LP{1.4cm}P{2.0cm}P{2.2cm}P{2.3cm}@{}}
\toprule
Stratum & Coverage & FC 5 / 10\mm & AUC ours / SED & Mean error (rigid) \\
\midrule
State 1 & 0.920 & 0.008 / 0.032 & 0.97 / 0.93 & 2.23 (4.21) \\
State 2 & 0.810 & 0.063 / 0.075 & 0.89 / 0.83 & 3.91 (7.26) \\
State 4 & 0.969 & 0.011 / 0.022 & 0.94 / 0.89 & 1.90 (3.05) \\
State 5 & 0.991 & 0.001 / 0.005 & 0.98 / 0.95 & 1.33 (1.82) \\
Visibility $<0.48$ & 0.919 & 0.027 / 0.049 & 0.90 / 0.84 & 3.29 (4.53) \\
Visibility $>0.73$ & 0.977 & 0.006 / 0.003 & 0.90 / 0.78 & 0.99 (2.46) \\
\bottomrule
\end{tabularx}
\end{table}

\emph{Gross pose failures and an adequacy gate (exploratory, post hoc).} Four of 680 crops (visibility
0.21 to 0.54) fell into a wrong rigid basin (mean error 31 to 55\mm) and were certified at 10\mm. Surface
residual RMS above 1.5\mm\ flagged 8 of 680 crops, including all four. The threshold was chosen after
seeing the results and is not a validated gate.

\emph{Posterior side, tails and reliability (post hoc).} Most crops include part of the loaded
posterior side, which a clinical anterior exposure would not show (median 39\% of a crop's points); on the
14 crops with under 10\%, coverage was 0.972 and 65\% of target-cases were certified at 5\mm\ with 0.2\%
false (post hoc; too few crops for intervals). Errors are heavier-tailed than Gaussian: most are smaller than predicted and a
few much larger. Coverage was 0.845 at the nominal 50\% level and 0.970 at 99\%, and below the certification
threshold $p_t$ was overconfident (targets with $p_t$ between 0.3 and 0.5 ended within 5\mm\ in 14\% of
cases against 44\% predicted, and in 15\% without the gross failures, which contributed few of these
target-cases). Above $p_t=0.8$ the reliability was close to nominal. On the challenge under v4 the pattern
was reversed: conservative in the middle range and overconfident at the top (9\% of target-cases with
$p_t\ge0.9$ exceeded 5\mm\ against 3\% predicted). As probability forecasts of being within 5\mm, $p_t$ had
a Brier skill of 0.37 over the base rate on P2P but none on the challenge ($-0.03$), where its value lies
in ranking (AUC 0.73) rather than in its absolute level below the threshold (post hoc).

\FloatBarrier
\section{Acquisition and stopping (simulation only)}
\label{sec:s-e3}

\begin{figure}[!htbp]
\centering
\includegraphics[width=\textwidth]{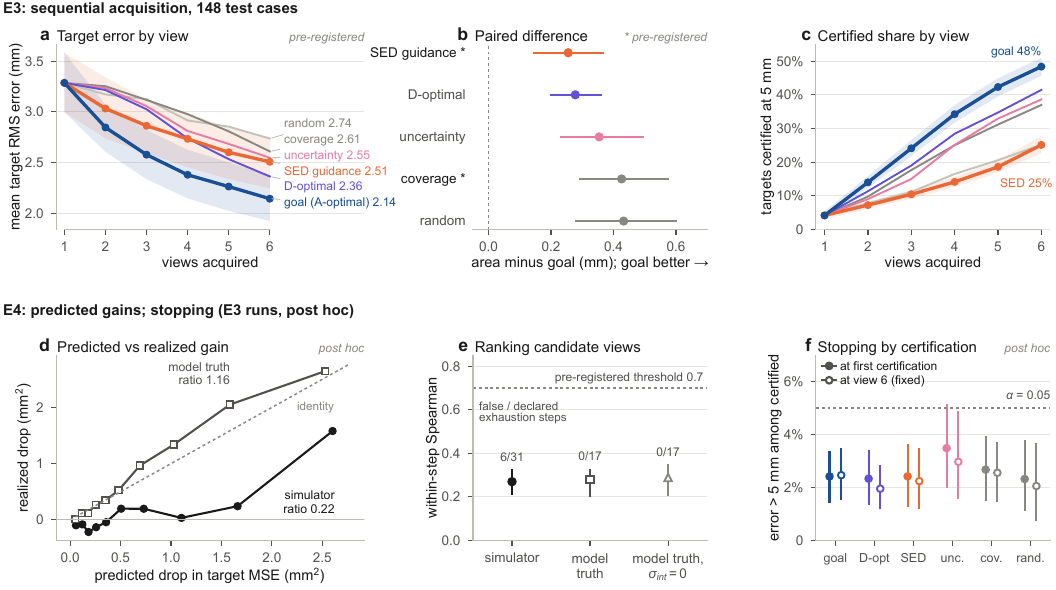}
\caption{Acquisition and stopping (simulation only; P2P in silico, independent neo-Hookean simulator; 16
test anatomies, 148 cases). (a--c) E3, pre-registered: (a) mean target RMS error against views per policy, with 95\%
anatomy-bootstrap bands for the goal policy and SED guidance; labels: value at view 6. (b) Paired difference in area
(mean RMS over views 1--6) against the goal policy, with 95\% anatomy-cluster bootstrap intervals; asterisks: the
pre-registered contrasts. (c) Share of targets certified at 5\mm\ after each view (colours as in a). (d--f) E4 and
post hoc analyses: (d) realized against predicted drop in mean squared target error, by decile of predicted drop, on
the independent simulator (E4) and on truths drawn from the model (post hoc control, 5 library anatomies $\times$ 4
draws); dashed: identity; labels: ratio of pooled realized to predicted drop. (e) Within-step Spearman correlation of
predicted and realized gain with 95\% anatomy-bootstrap intervals (simulator: the pre-registered analysis, which
failed; controls post hoc: square, truths drawn from the model; triangle, the same with the interior error removed
from the truth), against the pre-registered threshold 0.7; labels: false over declared exhaustion steps. (f)
False-certified rate at 5\mm\ at each target's first certification (filled) and at a fixed six views (open), per
policy, with 95\% anatomy-bootstrap intervals (post hoc); dashed: $\alpha$.}
\label{fig:s-acq}
\end{figure}

Fig.~\ref{fig:s-acq} summarizes E3 and E4 and the post hoc analyses of this section.

\emph{Run.} 936 jobs (6 policies $\times$ 148 cases, plus the oracle on the 48 E4 cases), no failures, 6.0\,h
on 20 CPU workers. Without registration, mean target RMS was 4.36\mm\ (median 4.19\mm). The goal policy
picked the largest predicted gain at every one of the 240 E4 steps, and the counterfactual RMS of that
candidate equalled the next step's RMS (bookkeeping check).

\emph{By depth.} RMS from view 1 to view 6 (Table~\ref{tab:s-depth}). Goal wins for shallow and middle
targets and ties with SED guidance for deep ones. On the E4 subset, goal recovered 24\% of the oracle's
gain over random; every other policy was worse than random there.

\begin{table}[!htbp]
\centering
\caption{E3 target RMS by depth from the access region, view 1 $\to$ view 6 (mm).}
\label{tab:s-depth}
\small\begin{tabular}{@{}llll@{}}
\toprule
Policy & 0--10\mm & 10--25\mm & $>25$\mm \\
\midrule
Goal & 3.69 $\to$ 1.80 & 2.83 $\to$ 1.99 & 2.98 $\to$ 2.34 \\
SED & 3.69 $\to$ 2.71 & 2.83 $\to$ 2.22 & 2.98 $\to$ 2.28 \\
D-optimal & 3.69 $\to$ 2.16 & 2.83 $\to$ 2.11 & 2.98 $\to$ 2.54 \\
Coverage & 3.69 $\to$ 2.49 & 2.83 $\to$ 2.36 & 2.98 $\to$ 2.66 \\
\bottomrule
\end{tabular}
\end{table}

\emph{Certificates after six views} (Table~\ref{tab:s-cert}). Nothing is certifiable at 3\mm\ under any
policy: $\sigma_{\mathrm{int}}=1.53$\mm\ alone puts the 95\% radius above 3\mm.

\begin{table}[!htbp]
\centering
\caption{Certificates after six views, primary run, all six policies (simulation only).}
\label{tab:s-cert}
\small\begin{tabular}{@{}lllll@{}}
\toprule
Policy & Coverage & Cert.\ 5\mm & FC 5\mm & FC 10\mm \\
\midrule
Goal & 0.956 & 48\% & 2.5\% & 1.2\% \\
D-optimal & 0.941 & 41\% & 2.0\% & 1.3\% \\
Uncertainty & 0.933 & 39\% & 3.0\% & 1.9\% \\
Coverage & 0.934 & 37\% & 2.6\% & 2.0\% \\
SED & 0.949 & 25\% & 2.2\% & 1.5\% \\
Random & 0.934 & 25\% & 2.1\% & 1.9\% \\
\bottomrule
\end{tabular}
\end{table}

\emph{Secondary arm 1: posterior load support (pre-registered robustness).} Goal area 2.38\mm\ against
2.66 (SED), 2.69 (uncertainty), 2.76 (D-optimal), 2.76 (coverage) and 2.80\mm\ (random); goal coverage
0.976, 53\% certified at 5\mm\ with 1.6\% false. E4: within-step Spearman 0.20; false exhaustion 1 of 34.
\emph{Post hoc:} paired by case, whole support was worse than posterior support by $+0.21$\mm\ (0.14 to
0.27) in goal area. The library had preferred whole support by 0.02 nats per target in interior log
score; on the test set the same criterion favoured the posterior support by 0.18. The selection margin was
within noise, and its uncertainty was not estimated before the choice.

\emph{Secondary arm 2: unmodelled correlated sensor noise (pre-registered, descriptive).} 0.5\mm\ of noise
correlated over 5\mm\ along each view was added and not modelled. Goal area 2.90\mm\ (SED 3.07, D-optimal
3.15, uncertainty 3.24, random 3.28, coverage 3.31); SED $-$ goal $+0.17$\mm\ (0.04 to 0.30). Goal coverage
0.945; false-certified 3.4\% at 5\mm\ and 1.5\% at 10\mm. Post hoc, paired against the white sensor, the
correlation cost $+0.32$\mm\ (0.26 to 0.39) in goal area, worse in 87\% of cases. Within-step Spearman fell to
0.13, and the chosen view made the error worse in 36\% of steps.

\emph{Gain calibration (post hoc).} Over all 11,415 candidates, mean realized over mean predicted drop in
mean squared target error was 0.22 ($-0.23$ to 0.59); the slope through 0 was 0.40 (0.06 to 0.72). The lower
half of candidates by predicted drop (0.06 to 0.36\,mm$^2$) made the error worse on average ($-0.04$ to
$-0.22$\,mm$^2$); only the top decile (predicted 2.6\,mm$^2$) realized a large share (1.6\,mm$^2$).

\emph{Model-truth control (post hoc).} 5 library anatomies $\times$ 4 truths drawn from the model
(whole-support modes, rigid prior, discrepancy, $\sigma_{\mathrm{int}}$ 1.53\mm), with everything else as
in the primary run (Table~\ref{tab:s-control}). All 20 cases chose the same six-view sequence with and
without interior error in the truth, so the two controls are exactly paired.

\begin{table}[!htbp]
\centering
\caption{E4 under model truth (post hoc).}
\label{tab:s-control}
\small\begin{tabular}{@{}lll@{}}
\toprule
Metric & $\sigma_{\mathrm{int}}$ 1.53\mm & $\sigma_{\mathrm{int}}$ 0 \\
\midrule
Within-step Spearman & 0.28 (0.20, 0.33) & 0.29 (0.21, 0.35) \\
Realized / predicted MSE drop & 1.16 (0.81, 1.61) & 1.22 (0.88, 1.61) \\
Slope through 0 & 1.13 (0.87, 1.60) & 1.18 (0.93, 1.59) \\
Chosen view made RMS worse & 13\% & 14\% \\
False exhaustion & 0 of 17 & 0 of 17 \\
\bottomrule
\end{tabular}
\end{table}

\emph{Certification stopping (post hoc).} Table~\ref{tab:s-stop}. At 10\mm\ every target is certified
after the first view; the false rate is 2.0\% there and 1.2 to 2.0\% at view 6.

\begin{table}[!htbp]
\centering
\caption{False-certified rate at 5\mm\ at each target's first certification against a fixed six views
(post hoc; primary run).}
\label{tab:s-stop}
\small\begin{tabular}{@{}llll@{}}
\toprule
Policy & Ever certified & First certification & View 6 \\
\midrule
Goal & 48.4\% & 2.4\% (1.4, 3.4) & 2.5\% \\
D-optimal & 41.5\% & 2.3\% (1.4, 3.4) & 2.0\% \\
Uncertainty & 38.7\% & 3.5\% (2.0, 5.2) & 3.0\% \\
Coverage & 37.0\% & 2.7\% (1.5, 4.0) & 2.6\% \\
SED & 25.1\% & 2.4\% (1.3, 3.6) & 2.2\% \\
Random & 25.2\% & 2.3\% (1.1, 3.8) & 2.1\% \\
\bottomrule
\end{tabular}
\end{table}

\emph{Policy comparison and E4 summary.} Table~\ref{tab:s-e3main} gives the area under the error curve for every policy, and Table~\ref{tab:s-e4main} sets the failed E4 criteria beside the model-truth control (Section~III-C of the main text).

\begin{table}[!htbp]
\centering
\caption{E3, sequential acquisition (simulation only; P2P in silico, 16 test anatomies, 148 cases).
Area = mean target RMS over views 1--6 (mm). Intervals: anatomy-cluster bootstrap.}
\label{tab:s-e3main}
\footnotesize\setlength{\tabcolsep}{4pt}\begin{tabular}{@{}lllll@{}}
\toprule
Policy & View 1 & View 6 & Area & Area $-$ goal \\
\midrule
Goal (A-GOODE) & 3.29 & 2.14 & 2.58 & --- \\
SED guidance & 3.29 & 2.51 & 2.84 & $+0.25$ (0.14, 0.37) \\
D-optimal on $\theta$ & 3.29 & 2.36 & 2.86 & $+0.28$ (0.20, 0.36) \\
Uncertainty & 3.29 & 2.55 & 2.94 & $+0.35$ (0.23, 0.50) \\
Coverage & 3.29 & 2.61 & 3.01 & $+0.43$ (0.29, 0.58) \\
Random & 3.29 & 2.74 & 3.01 & $+0.43$ (0.28, 0.60) \\
\bottomrule
\end{tabular}
\end{table}

\begin{table}[!htbp]
\centering
\caption{E4 and its post hoc control (simulation only). Intervals: anatomy-cluster bootstrap (16 test
anatomies; 5 library anatomies for the control).}
\label{tab:s-e4main}
\footnotesize\begin{tabularx}{\textwidth}{@{}Lll@{}}
\toprule
Metric & Simulator truth & Model truth \\
\midrule
Within-step Spearman & 0.27 (0.21, 0.33) & 0.28 (0.20, 0.33) \\
Realized / predicted MSE drop & 0.22 ($-0.23$, 0.59) & 1.16 (0.81, 1.61) \\
False exhaustion & 6 of 31 & 0 of 17 \\
Chosen view made RMS worse & 23\% of steps & 13\% \\
\bottomrule
\end{tabularx}
\end{table}

\FloatBarrier
\section{Planning-time maps (E7; simulation only)}
\label{sec:s-e7}

All 21 in-silico anatomies, the primary model with its rigid prior (2\mm, $1^\circ$), planning covariances
at every interior volumetric vertex,
$\sigma_{\mathrm{int}}^2 I$ added (Table~\ref{tab:s-e7}). Median 95\% radius at an interior target: prior
8.9\mm; whole access 4.76\mm\ (open) and 5.37\mm\ (laparoscopic); floor 4.37 and 4.88\mm. A first run used
the load basis's default rigid prior (10\mm, $5^\circ$): the prior radius was then 31.9\mm, and no other
reported quantity changed by more than one percentage point or 0.01\mm.

\begin{table}[!htbp]
\centering
\caption{E7: share of interior vertices certifiable before any data.}
\label{tab:s-e7}
\footnotesize\setlength{\tabcolsep}{4pt}\begin{tabularx}{\textwidth}{@{}P{5.2cm}LL@{}}
\toprule
Quantity & Open & Laparoscopic \\
\midrule
Access, share of surface vertices (median) & 48\% & 28\% \\
5\mm, whole access (per anatomy) & 73\% (58--80\%) & 46\% (31--55\%) \\
5\mm, floor & 85\% & 64\% \\
5\mm, whole access, depth 0--10 / 10--25 / $>25$\mm & 93 / 70 / 29\% & 85 / 48 / 9\% \\
3\mm\ / 10\mm & 0\% / 100\% & 0\% / 100\% \\
\bottomrule
\end{tabularx}
\end{table}

\FloatBarrier
\section{E7-V: planning calls against exhaustive acquisition (simulation only)}
\label{sec:s-e7v}

\emph{Protocol.} Fixed and marked final on 2026-11-13 before any test case ran. Same 148 test cases,
targets and rigid offsets as E3/E4; primary model frozen (whole support, library calibration, rigid prior
2\mm\ and $1^\circ$). The posterior load support, which did better on the E3 test set (post hoc), was
deliberately not adopted, since that would be tuning on test results. Exhaustive acquisition simulates one
view of every access triangle with the model's own sensor (0.5\mm\ white per raw point, one point per
3\,mm$^2$, 3\mm\ voxels) and registers with the global search. SED uses $\delta$ to the nearest
exhaustively acquired point after rigid ICP, and $k$ from each anatomy's bump modes ($\omega$ from 2,851
to 3,561\,m$^{-2}$, except one anatomy at 1,527\,m$^{-2}$). The intraoperative variant computes the decomposition
after E3's fixed first view.

\emph{Library pilot and full library (calibration data, not a test).} A 10-case pilot (5 anatomies $\times$
2 deformations) suggested strong conservativeness (planning coverage 0.997), which motivated arm F. The
full library (49 cases) did not confirm it (Table~\ref{tab:s-e7vlib}); the pilot's conservativeness was
mostly a small-sample effect. In the pilot a case took 385 to 760\,s on one core.

\begin{table}[!htbp]
\centering
\caption{E7-V on the library (49 cases, 5 anatomies; calibration data). Open exposure, $\tau=5$\mm,
primary $\sigma_{\mathrm{int}}=1.53$\mm\ unless stated.}
\label{tab:s-e7vlib}
\small\begin{tabular}{@{}ll@{}}
\toprule
Quantity & Value \\
\midrule
Realized RMS error & 2.36\mm \\
G1 planning coverage & 0.964 (0.92, 0.99) \\
G2 ``suffices'' above 5\mm & 1.8\% of 956 (0.3, 4.3\%) \\
G3 AUC $1-p_A$ / SED & 0.79 / 0.69 (diff.\ 0.10; 0.03, 0.20) \\
Events (error $>5$\mm) & 4.5\% \\
Categories: suffices / sensing / escalate & 65 / 12 / 23\% \\
Above 5\mm\ per category & 1.8 / 1.2 / 13.7\% \\
Predicted certifiable by depth & 96 / 70 / 30\% \\
Realized within 5\mm\ by depth & 98 / 97 / 91\% \\
Laparoscopic G1, G2, AUC ours / SED & 0.936, 1.7\%, 0.77 / 0.64 \\
Intraoperative: coverage of $C_S$ after view 1 & 0.924 \\
Arm F ($\sigma_{\mathrm{int,full}}$ 0.737, in sample): G1 & 0.905 \\
Arm F: 3\mm\ suffices / of them above 3\mm & 57\% / 6.0\% \\
\bottomrule
\end{tabular}
\end{table}

\emph{Arm F calibration.} $\sigma_{\mathrm{int,full}}$ maximizes the mean interior log predictive density of
the library's exhaustive errors under $C_S+\sigma^2 I$ (open exposure, 30 targets per case): 0.737\mm\
(anatomy bootstrap 0.34 to 1.17\mm, 500 resamples; per-anatomy 0.10, 0.54, 0.57, 0.82 and 1.61\mm). The
laparoscopic fit was 1.15\mm\ (0.40 to 1.81), suggesting that part of the fitted level is still
access-dependent. On the library, the open log score favoured $\sigma_{\mathrm{int,full}}$ by 0.50 nats
($-0.15$ to 1.04; 4 of 5 anatomies), the laparoscopic one did not ($-0.07$).

\emph{Test run.} 148 of 148 cases, no failures; a median of 1,070\,s per case on one core (10th to 90th
percentile 607 to 1,695\,s), with another project sharing the machine. All intervals: 95\% anatomy-cluster
bootstrap, 2000 resamples. Go/no-go~3 passed (Table~\ref{tab:s-e7v}).

\begin{table}[!htbp]
\centering
\caption{E7-V test results (simulation only; 16 anatomies, 148 cases, 4,440 target-cases per exposure;
pre-registered). Primary model ($\sigma_{\mathrm{int}}=1.53$\mm) unless stated.}
\label{tab:s-e7v}
\footnotesize\setlength{\tabcolsep}{4pt}\begin{tabularx}{\textwidth}{@{}P{4.6cm}LL@{}}
\toprule
Quantity & Open (primary) & Laparoscopic \\
\midrule
G1 planning coverage & 0.966 (0.954, 0.978) & 0.942 (0.922, 0.962) \\
G2 ``suffices'' above 5\mm & 1.2\% of 2,847 (0.7, 1.7) & 2.0\% of 1,770 (1.5, 2.5) \\
G3 AUC $1-p_A$ & 0.784 (0.748, 0.821) & 0.738 (0.702, 0.772) \\
\quad AUC SED $S_p$ & 0.664 (0.617, 0.697) & 0.641 (0.589, 0.678) \\
\quad AUC depth & 0.680 (0.626, 0.722) & 0.671 (0.628, 0.705) \\
\quad $1-p_A$ minus SED & 0.120 (0.078, 0.168) & 0.097 (0.062, 0.137) \\
\quad $1-p_A$ minus depth & 0.105 (0.053, 0.160) & 0.066 (0.029, 0.106) \\
Realized within 5\mm\ (mean $p_A$) & 0.958 (0.941) & 0.926 (0.914) \\
Realized RMS error & 2.33\mm & 2.90\mm \\
Every vertex: predicted certifiable & 71.5\% & 47.1\% \\
\quad realized within 5\mm & 96.4\% (95.3, 97.4) & 93.5\% (91.7, 95.3) \\
\quad predicted-certifiable above 5\mm & 1.3\% (0.9, 1.8) & 2.0\% (1.3, 2.6) \\
\bottomrule
\end{tabularx}
\end{table}

\emph{Decision by outcome} (Table~\ref{tab:s-e7vdec}). At 3\mm\ nothing is certifiable under the primary
level, as the bound in the main text implies (it needs $\sigma_{\mathrm{int}}\le1.07$\mm), although 88.5\% of open-access targets ended within
3\mm\ against a mean $p_A$ of 0.594. At 10\mm\ every target is marked ``surface suffices''; the AUCs then
rest on 0.7\% events (open: $1-p_A$ 0.706 against SED 0.658, difference 0.048, $-0.044$ to 0.141). Median
realized error per planning category at 5\mm: 0.81, 1.25 and 1.78\mm\ (open), 0.86, 1.30 and 1.83\mm\
(laparoscopic).

\begin{table}[!htbp]
\centering
\caption{E7-V decision by outcome (test set, primary model). Share of targets per planning category, with
the share above $\tau$ in parentheses; then the share certified after exhaustive acquisition and its
false-certified rate. At 3\mm\ every target falls in the model-limited branch of the decision rule
($\sigma_{\mathrm{int}}>1.07$\mm), reported as escalate in the pre-registered analysis.}
\label{tab:s-e7vdec}
\small\begin{tabular}{@{}llllll@{}}
\toprule
Exposure & $\tau$ & Suffices & Sensing & Escalate & Certified (false) \\
\midrule
Open & 3\mm & 0\% & 0\% & 100\% (11.5) & 0\% \\
 & 5\mm & 64\% (1.2) & 12\% (5.4) & 24\% (11.5) & 65.5\% (1.5) \\
 & 10\mm & 100\% (0.7) & 0\% & 0\% & 100\% (0.7) \\
Lap. & 3\mm & 0\% & 0\% & 100\% (17.8) & 0\% \\
 & 5\mm & 40\% (2.0) & 17\% (5.3) & 44\% (13.1) & 42.5\% (2.7) \\
 & 10\mm & 100\% (1.4) & 0\% & 0\% & 100\% (1.4) \\
\bottomrule
\end{tabular}
\end{table}

\emph{Reliability of $p_A$ at 5\mm, open, bins of 0.1} (bin: $n$, mean $p_A$, realized within 5\mm):
0.6--0.7: 8, 0.68, 0.88; 0.7--0.8: 133, 0.77, 0.87; 0.8--0.9: 725, 0.86, 0.88; 0.9--1.0: 3,574, 0.97,
0.98. Conservative below 0.9, close to calibrated above.

\emph{Exposure contrast} (open $-$ laparoscopic, share within 5\mm, paired by case): predicted 0.027 (0.024
to 0.030), realized 0.032 (0.018 to 0.047), difference 0.005 ($-0.007$ to 0.017).

\emph{By depth} (open, 5\mm; 0--10 / 10--25 / $>25$\mm): predicted certifiable 94 / 70 / 29\%; realized
within 5\mm\ 98 / 96 / 93\%; AUC of $1-p_A$ within the band 0.85 / 0.73 / 0.72; RMS 1.64 / 2.24 /
2.93\mm. Laparoscopic: 85 / 47 / 10\%; 98 / 93 / 89\%; 0.68 / 0.68 / 0.68; 1.84 / 2.82 / 3.40\mm.

\emph{Intraoperative variant} (open, after E3's first view): coverage of $C_S$ 0.948 (0.934 to 0.962); AUC
of $1-p_A$ given that view for the exhaustive outcome 0.785 (0.749 to 0.821); 1.2\% (0.8 to 1.7\%) of the
targets that suffice given that view exceeded 5\mm\ after exhaustive acquisition.

\emph{Arm F, test set} (Table~\ref{tab:s-e7vF}). F1 passed for the open exposure; F3 passed. Under
$\sigma_{\mathrm{int,full}}$ the laparoscopic exposure would fail G1. At 10\mm, $p_A\approx1$ for every target,
so its AUC (0.51) is uninformative. Per-anatomy full-access levels fitted on the test set (descriptive, open):
0.22, 0.40, 0.50, 0.54, 0.54, 0.54, 0.55, 0.65, 0.80, 0.93, 0.95, 0.96, 1.05, 1.14, 1.24 and 1.30\mm; 13 of 16
below 1.07\mm. Laparoscopic: pooled 1.05\mm, 0.18 to 1.80\mm, 9 of 16 below.

\begin{table}[!htbp]
\centering
\caption{E7-V arm F on the test set (simulation only; pre-registered secondary; $\sigma_{\mathrm{int,full}}=0.737$\mm,
fitted on the library).}
\label{tab:s-e7vF}
\footnotesize\setlength{\tabcolsep}{4pt}\begin{tabularx}{\textwidth}{@{}P{4.6cm}LL@{}}
\toprule
Quantity & Open & Laparoscopic \\
\midrule
F1 log density, full $-$ partial (nats) & 0.41 (0.19, 0.63) & 0.04 ($-0.20$, 0.27) \\
\quad anatomies favouring full & 13 of 16 & 9 of 16 \\
F2 G1 planning coverage & 0.917 (0.896, 0.937) & 0.888 (0.858, 0.917) \\
F2 G2 ``suffices'' above 5\mm & 3.5\% of 4,122 & 5.7\% of 3,846 \\
F2 G3 AUC $1-p_A$ / SED & 0.780 / 0.664 & 0.735 / 0.641 \\
Mean $p_A$ / realized within 5\mm & 0.990 / 0.958 & 0.982 / 0.926 \\
F3 ``suffices'' at 3\mm & 55\% & 29\% \\
\quad of them above 3\mm & 3.8\% (2.5, 5.2) & 5.0\% (3.5, 6.5) \\
Mean $p_A$ / realized within 3\mm & 0.885 / 0.885 & 0.811 / 0.822 \\
Certified at 3\mm\ after exhaustive (false) & 57.2\% (4.1\%) & 31.5\% (5.8\%) \\
Above 3\mm: suffices / sensing / escalate & 3.8 / 12.6 / 25.0\% & 5.0 / 13.3 / 26.4\% \\
Full-access level fitted on test (descr.) & 0.80\mm & 1.05\mm \\
\bottomrule
\end{tabularx}
\end{table}

\FloatBarrier
\section{E8: escalation to subsurface landmarks (real deformation, simulated localization)}
\label{sec:s-e8}

\begin{figure}[!htbp]
\centering
\includegraphics[width=\textwidth]{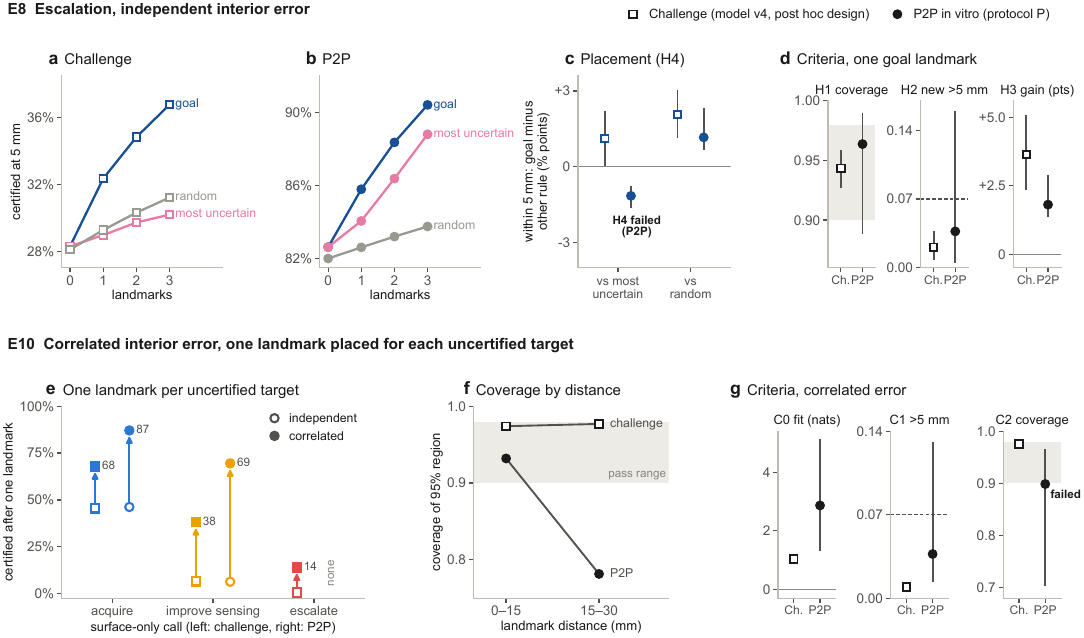}
\caption{Escalation to subsurface landmarks after surface registration (real deformation of liver
phantoms; landmark localization simulated, 1\mm\ per axis; pre-registered; the challenge model is of post hoc design;
squares: challenge, model v4; circles: P2P, protocol P; in (e) open and filled mark the interior error model instead).
Top, E8 (interior model error independent between points). (a, b) Share of target-cases certified at 5\mm\ against
the number of landmarks, by placement rule: goal (most new certificates), the most uncertain target, random; each
rule's values exclude the targets it uses as landmarks, so the starting values differ slightly. (c) Prediction H4:
realized share within 5\mm\ after one landmark, goal minus each other rule, paired by case (marker shape: source); it
failed on P2P against the most uncertain target. (d) Primary criteria for one goal landmark: H1, coverage of the 95\%
region (shaded: pass range $[0.90,0.98]$); H2, newly certified target-cases above 5\mm\ (dashed: limit 0.07); H3,
gain in the share within 5\mm\ (percentage points). Bottom, E10 (spatially correlated interior error, Mat\'ern 3/2,
$\ell=40.7$ to 43.1\mm\ on the challenge folds, 41.6\mm\ carried to P2P). (e) One landmark placed for each
target-case that surface data could not certify at 5\mm: share certified, by surface-only call (colour), under
independent (open) and correlated (filled) interior error (left of each pair: challenge; right: P2P); P2P has no
escalate targets. (f) Coverage of the 95\% region after that landmark under correlated error, by the landmark's
distance from the target (beyond 30\mm, 16 and 4 target-cases, not shown). (g) Primary criteria: C0, held-out joint
log density of the surface-only errors, correlated minus independent, per target; C1, certified target-cases above
5\mm\ (limit 0.07); C2, coverage of the 95\% region (pass range shaded), which failed on P2P. Intervals: 95\%
two-level cluster bootstrap.}
\label{fig:s-landmarks}
\end{figure}

Fig.~\ref{fig:s-landmarks} summarizes E8 (top) and E10 (bottom; Section~\ref{sec:s-e10}).

\emph{Protocol.} Fixed and marked final on 2026-11-13 before any test case ran. The surface registration of
every case was re-run and reproduced the stored surface-only errors exactly (112 of 112 challenge datasets,
680 of 680 P2P crops). Landmarks are targets (the only points with ground truth); a landmark's measurement is
its CT position plus $\Normal(0,s_{\mathrm{loc}}^2I)$. Conditioning is exact at the converged surface
linearization, per noise-level component, with component weights updated by the measurement's predictive
density. Placement is greedy on the dominant component's covariance. A pilot on 8 P2P calibration crops
checked code and timing (21 to 108\,s per crop); its outcomes were inspected before freezing and informed the
H4 prediction. Challenge: model v4, of post hoc design.

\begin{table}[!htbp]
\centering
\caption{E8 by placement rule and number of landmarks ($s_{\mathrm{loc}}=1$\mm, $\tau=5$\mm; pre-registered
secondary; challenge: model v4, of post hoc design). Cert.: share certified; new FC: share of newly certified above 5\mm; within: realized share within
5\mm; TRE: mean error (mm). Values with 0 landmarks exclude the targets later used as landmarks, so they
differ slightly from the main text.}
\label{tab:s-e8rules}
\footnotesize\setlength{\tabcolsep}{4pt}\begin{tabularx}{\textwidth}{@{}P{2.5cm}P{1.8cm}LLLL@{}}
\toprule
Source, rule & Landmarks & Cert. & New FC & Within & TRE \\
\midrule
Challenge, before & 0 & 0.283 & --- & 0.769 & 3.73 \\
\quad goal & 1 / 2 / 3 & 0.323 / 0.348 / 0.368 & 2.1 / 2.0 / 2.2\% & 0.805 / 0.820 / 0.834 & 3.49 / 3.38 / 3.29 \\
\quad most uncertain & 1 / 2 / 3 & 0.290 / 0.297 / 0.302 & 5.9 / 5.9 / 5.2\% & 0.796 / 0.809 / 0.817 & 3.58 / 3.50 / 3.44 \\
\quad random & 1 / 2 / 3 & 0.293 / 0.303 / 0.312 & 4.3 / 4.6 / 3.7\% & 0.784 / 0.800 / 0.811 & 3.63 / 3.52 / 3.44 \\
P2P, before & 0 & 0.826 & --- & 0.930 & 1.91 \\
\quad goal & 1 / 2 / 3 & 0.858 / 0.884 / 0.904 & 3.7 / 2.5 / 1.9\% & 0.948 / 0.963 / 0.973 & 1.68 / 1.50 / 1.39 \\
\quad most uncertain & 1 / 2 / 3 & 0.841 / 0.864 / 0.888 & 4.0 / 2.8 / 2.7\% & 0.961 / 0.973 / 0.979 & 1.55 / 1.41 / 1.33 \\
\quad random & 1 / 2 / 3 & 0.826 / 0.832 / 0.838 & 3.4 / 4.5 / 3.1\% & 0.933 / 0.938 / 0.943 & 1.87 / 1.80 / 1.74 \\
\bottomrule
\end{tabularx}
\end{table}

\emph{Secondary results.} Table~\ref{tab:s-e8rules} gives every rule and number of landmarks. Coverage after escalation was 0.938 to 0.950 (challenge) and 0.956 to 0.977 (P2P)
for every rule and number of landmarks. Realized over predicted drop in mean squared error, goal, one
landmark: 1.47 (1.05 to 1.96) on the challenge and 6.2 (2.4 to 20.5) on P2P, where landmarks remove much of
the heavy-tailed error. With $s_{\mathrm{loc}}=2$\mm: challenge coverage 0.942, 31.4\% certified, 4.5\% of
new certificates above 5\mm; P2P 0.962, 84.8\%, 4.8\%. At 3\mm\ nothing was certifiable (model-limited). At
10\mm\ on the challenge, 456 target-cases were newly certified, 0.4\% of them false.

\emph{By surface-only call} (goal, one landmark, newly certified share): challenge, acquire 12.4\% (2.1\%
false), improve sensing 0.2\%, escalate 0\%; P2P, acquire 18.7\% (3.7\% false), improve sensing 0.3\% (P2P
has no escalate targets at 5\mm). With three landmarks: challenge 23.8, 1.8 and 0.1\%; P2P 42.2 and 2.2\%.

\emph{By distance from the landmark} (goal, one landmark): challenge, 32\% newly certified within 20\mm\ (none
false) and 2.5\% beyond 40\mm\ (3.4\% false); P2P, 30\% (1.9\% false) and 0.4\% (6.5\% false).

\emph{Gross surface-only errors} (mean error above 5\mm: 11 challenge datasets, 30 P2P crops). Challenge:
mean error 5.27 to 4.64\mm\ with one landmark and 4.33\mm\ with three. P2P: 13.7 to 12.0 and 10.5\mm;
coverage 0.55 to 0.59 and 0.67; the false-certified rate at 5\mm\ stayed near 0.3. A linear update does not
leave a wrong rigid basin.

\emph{P2P at 10\mm\ (post hoc diagnosis).} Of the 434 target-cases newly certified at 10\mm, 47.5\% exceeded
10\mm. They were 434 of the 548 target-cases (0.7\%) that surface data left uncertified, with surface-only $p$ just below the threshold
(median 0.94) and large errors (median 17\mm\ among the false ones). A landmark a median 43\mm\ away shrank
their predicted spread slightly (median 6.4 to 5.9\mm), enough to cross the threshold, while their errors
stayed large (median 17 to 14\mm). They are spread over ordinary crops in all four states, not the gross
pose failures.

\emph{A landmark placed for each target (post hoc, challenge).} For every target-case that surface data did
not certify at 5\mm, the landmark (another target) maximizing that target's own $p$ was chosen from the
covariance, measured and applied (Table~\ref{tab:s-e8target}).

\begin{table}[!htbp]
\centering
\caption{Landmarks placed for one target at a time (post hoc; challenge, model v4; $s_{\mathrm{loc}}=1$\mm,
$\tau=5$\mm). Certified (share above 5\mm\ among them) and realized share within 5\mm.}
\label{tab:s-e8target}
\footnotesize\setlength{\tabcolsep}{4pt}\begin{tabularx}{\textwidth}{@{}P{2.3cm}P{1.0cm}LLL@{}}
\toprule
Surface-only call & $n$ & 1 landmark & 2 landmarks & Within 5\mm: before / 1 / 2 \\
\midrule
Acquire & 5,787 & 45.5\% (2.4\%) & 62.7\% (1.3\%) & 0.75 / 0.96 / 0.98 \\
Improve sensing & 4,294 & 6.5\% (0.4\%) & 24.3\% (0.0\%) & 0.65 / 0.95 / 0.98 \\
Escalate & 2,720 & 0.6\% (0.0\%) & 16.4\% (0.0\%) & 0.72 / 0.97 / 0.99 \\
\bottomrule
\end{tabularx}
\end{table}

Median landmark distance was 15 to 17\mm; mean error fell from 3.9 to 4.6\mm\ to 1.9 to 2.0\mm\ with two
landmarks in every category.

\FloatBarrier
\section{E9: a better sensor (simulation only)}
\label{sec:s-e9}

\emph{Protocol.} Fixed and marked final on 2026-11-13 before any test case ran. The 148 test cases, 30
targets per case and open exposure of E7-V; exhaustive acquisition with white sensor noise of 0.1\mm\ per raw
point instead of 0.5\mm, from the same random stream (positions identical by construction; equal raw-point
counts confirmed on two library cases), registered with the model's sensor level set to 0.1\mm; nothing else changed. Planning categories
from E7-V at 0.5\mm. Anatomy cluster bootstrap. Go/no-go~9 failed on B3 (Table~\ref{tab:s-e9}).

\begin{table}[!htbp]
\centering
\caption{E9 by planning call at 5\mm\ (simulation only; sensor 0.5 $\to$ 0.1\mm). Cert.: certified share
(predicted at planning with the 0.1\mm\ sensor in parentheses); FC: false-certified rate at 0.1\mm\ (in the
All row, the rate at 0.5\mm\ in parentheses).}
\label{tab:s-e9}
\footnotesize\setlength{\tabcolsep}{4pt}\begin{tabularx}{\textwidth}{@{}P{2.2cm}P{0.9cm}LP{1.3cm}LL@{}}
\toprule
Planning call & $n$ & Cert. & FC & Within 5\mm & RMS (mm) \\
\midrule
Surface suffices & 2,847 & 0.998 $\to$ 1.000 (1.000) & 1.9\% & 0.988 $\to$ 0.981 & 1.59 $\to$ 1.82 \\
Improve sensing & 519 & 0.127 $\to$ 0.626 (0.603) & 5.5\% & 0.946 $\to$ 0.948 & 2.65 $\to$ 2.52 \\
Escalate & 1,074 & 0 $\to$ 0.006 (0) & 6 of 6 & 0.885 $\to$ 0.883 & 3.52 $\to$ 3.75 \\
All & 4,440 & 0.655 $\to$ 0.716 (0.712) & 2.5\% (1.5\%) & 0.958 $\to$ 0.953 & 2.33 $\to$ 2.50 \\
\bottomrule
\end{tabularx}
\end{table}

\emph{Primary.} B1 coverage 0.960 (0.949 to 0.971), pass; B2 5.5\% (3.3 to 7.9\%), pass; B3 within-5\mm\
gain of ``improve sensing'' targets 0.002 ($-0.016$ to 0.021), fail. Specificity: certified-share gain of
``improve sensing'' minus ``escalate'' targets 0.493 (0.438 to 0.547). At 10\mm\ every target was certified
at both levels (false-certified 0.7\% $\to$ 1.2\%); at 3\mm\ none. Over all targets the share within 5\mm\ fell by 0.005 (0.001 to 0.009).

\emph{Post hoc.} Paired by case, RMS error changed by a median of $-0.09$\mm\ (10th to 90th percentile $-0.32$
to $+0.49$\mm); 63\% of cases improved, and the worst case worsened by 3.1\mm. Convergence was unchanged (141
of 148 at both levels). With less sensor noise more of the misfit is attributed to deformation; where the
simulator's loads differ from the model's, this overfits.

\FloatBarrier
\section{E10: correlated interior model error (real deformation, simulated localization)}
\label{sec:s-e10}

\emph{Correlated interior error: model.} In (2) of the main text the interior model error is independent between
points. For any statement about one target that is all that matters, but it means that a subsurface
measurement at one point says nothing about the model error at a target nearby. We therefore also consider
a spatially correlated interior error, $e_{\mathrm{int}}\sim\mathcal{GP}\bigl(0,\sigma_{\mathrm{int}}^2\,
k_\ell(\lVert x-x'\rVert)\,I_3\bigr)$, independent across axes, with a squared exponential or a Mat\'ern 3/2 kernel,
\begin{equation}
k_\ell(d)=\exp\!\left(-\frac{d^2}{2\ell^2}\right)
\quad\text{or}\quad
k_\ell(d)=\left(1+\frac{\sqrt3\,d}{\ell}\right)\exp\!\left(-\frac{\sqrt3\,d}{\ell}\right).
\label{eq:s-kernel}
\end{equation} The per-point variance stays $\sigma_{\mathrm{int}}^2$, so every single-target covariance,
and hence every surface-only certificate in this paper, is unchanged; only joint statements, such as what a
landmark buys for a target nearby, change. The kernel and the length $\ell$ are fitted on interior truth by
the joint log density of the library's target errors under $\Phi_T C_\theta\Phi_T^\top+\sigma_{\mathrm{int}}^2
K_\ell\otimes I_3$, where $K_\ell=[k_\ell(\lVert X_i-X_j\rVert)]$ over the targets, with
$\sigma_{\mathrm{int}}$ held fixed. A joint fit with $\sigma_{\mathrm{int}}$ free would change every
single-target certificate and is reported only descriptively. This extends the identifiability rule: the
correlation of interior error, like its level, is not identifiable from surface data and must come from a
library with interior truth.

\emph{Protocol.} Fixed and marked final on 2026-11-14 before any E10 run, with the fitted lengths below
written into it. Joint posteriors were recomputed for all 112 challenge datasets and 680 P2P crops and
reproduced the stored surface-only errors exactly. Interior error: per-axis variance $\sigma_{\mathrm{int}}^2$
unchanged, correlation $k_\ell$ of (\ref{eq:s-kernel}), independent across axes and of the
surface data. Challenge: $\ell$ and kernel fitted leave one state out by the training states' joint log
density of surface-only target errors (dominant noise component), $\sigma_{\mathrm{int}}$ fixed per fold. P2P:
the kernel chosen in most folds and the mean of its fold lengths. Landmark noise 1\mm\ per axis, the same
draw for the same landmark under both models. Challenge model v4 is of post hoc design. Fitted values in
Table~\ref{tab:s-e10fit}; results in Table~\ref{tab:s-e10}. Go/no-go~10 passed on the challenge and failed on
P2P (D2).

\begin{table}[!htbp]
\centering
\caption{E10 fitted correlation, leave one state out (challenge; training target truth only).}
\label{tab:s-e10fit}
\small\begin{tabular}{@{}lllll@{}}
\toprule
Held out & $\sigma_{\mathrm{int}}$ & Mat\'ern 3/2: $\ell$, gain & Sq.\ exp.: $\ell$, gain & Chosen \\
\midrule
A & 1.162\mm & 43.1\mm, $+1.11$ & 21.3\mm, $+0.79$ & Mat\'ern \\
B & 1.164\mm & 41.8\mm, $+1.06$ & 21.0\mm, $+0.75$ & Mat\'ern \\
C & 1.096\mm & 40.7\mm, $+1.01$ & 20.7\mm, $+0.72$ & Mat\'ern \\
D & 1.089\mm & 40.9\mm, $+1.00$ & 20.8\mm, $+0.71$ & Mat\'ern \\
\bottomrule
\end{tabular}
\end{table}

Gains are training joint log density per target over independent interior error (nats). P2P received
Mat\'ern 3/2 with $\ell=41.6$\mm. Descriptive: with $\sigma$ free the joint fit gives $\sigma$ 0.60 to 0.68\mm\
and $\ell$ 21 to 26\mm; the empirical correlation of surface-only target errors is 1.00, 0.99, 0.72, 0.47,
0.23 and 0.03 at 0--10, 10--20, 20--30, 30--45, 45--60 and 60--90\mm.

\begin{table}[!htbp]
\centering
\caption{E10 primary and secondary results. Unless stated, one landmark placed for each target not
certified by surface data, $\tau=5$\mm, independent $\to$ correlated interior error. Cert.: share certified
(share of these above 5\mm\ in parentheses). Independent-model values use E10's paired localization draws and
differ slightly from Table~\ref{tab:s-e8target} (acquire false share 2.2 against 2.4\%). P2P D1 passed on its
point estimate only (interval 1.4 to 13.0\%).}
\label{tab:s-e10}
\footnotesize\setlength{\tabcolsep}{4pt}\begin{tabularx}{\textwidth}{@{}P{4.4cm}LL@{}}
\toprule
Quantity & Challenge (12,801) & P2P (13,902) \\
\midrule
D0 log density gain per target & $+1.04$ (0.98, 1.14) & $+2.87$ (1.33, 5.10) \\
Cert., all (D1) & 22.9\% (2.0\%) $\to$ 46.4\% (1.0\%) & 45.1\% (1.8\%) $\to$ 86.6\% (3.7\%) \\
Coverage (D2) & 0.987 $\to$ 0.976 & 0.932 $\to$ 0.899 (failed) \\
Cert., acquire & 45.5\% (2.2\%) $\to$ 67.8\% (1.3\%) & 46.2\% (1.8\%) $\to$ 87.1\% (3.8\%) \\
Cert., improve sensing & 6.5\% (0.4\%) $\to$ 38.1\% (0.3\%) & 6.3\% (0\%) $\to$ 69.5\% (0.8\%) \\
Cert., escalate & 0.6\% (0\%) $\to$ 13.9\% (0\%) & --- \\
Two landmarks, cert. & 40.0\% (0.9\%) $\to$ 66.6\% (0.4\%) & 75.3\% (1.2\%) $\to$ 92.1\% (1.8\%) \\
Within 5\mm\ after (before 0.710 / 0.649) & 0.963 $\to$ 0.970 & 0.902 $\to$ 0.909 \\
3\mm, cert.\ (correlated) & 2.3\% (3.4\%) & 6.6\% (3.0\%) \\
Correlated, landmark 0--15\mm & 56.6\% (0.6\%), cov.\ 0.974 & 95.7\% (3.2\%), cov.\ 0.932 \\
Correlated, landmark 15--30\mm & 38.4\% (1.4\%), cov.\ 0.977 & 54.4\% (7.1\%), cov.\ 0.782 \\
Correlated, landmark $>30$\mm & 16 target-cases, all certified, none false & 4, all certified, none false \\
Cert.\ gain, correlated $-$ independent & $+23.5$ points (22.3, 25.0) & $+41.5$ points (24.5, 46.4) \\
Within 5\mm\ after: acquire / sensing / escalate (corr.) & 0.971 / 0.967 / 0.973 & 0.907 / 0.982 / --- \\
Coverage: acquire / sensing / escalate (corr.) & 0.957 / 0.986 / 0.999 & 0.896 / 0.984 / --- \\
3\mm, two landmarks, cert.\ (corr.) & 5.3\% (2.5\%) & 17.8\% (3.6\%) \\
10\mm, one landmark: cert.\ (false), indep.\ / corr. & 96.5\% (0\%) / 96.5\% (0\%) & 100\% (2.7\%) / 100\% (1.9\%) \\
10\mm, two landmarks, indep.\ / corr. & 96.5\% (0\%) / 96.6\% (0\%) & 100\% (1.1\%) / 100\% (0.6\%) \\
Go/no-go 10 & Passed & Failed (D2) \\
\bottomrule
\end{tabularx}
\end{table}

\emph{Goal rule, one landmark} (newly certified, false; coverage; within 5\mm): challenge 719 (2.1\%), 0.943,
0.805 independent and 938 (2.6\%), 0.941, 0.804 correlated; P2P 2,426 (3.7\%), 0.964, 0.949 and 4,248
(4.7\%), 0.961, 0.952.

\emph{Post hoc (descriptive).} On the P2P errors themselves the same criterion prefers $\ell=34$\mm\ pooled (53,
27, 32 and 38\mm\ in states 1, 2, 4 and 5), against the carried 41.6\mm, which captures 2.99 of the
3.15 nats per target available.

\FloatBarrier
\section{E11 to E13: calibrated risk scores; real deformation through an anterior exposure}
\label{sec:s-e11e12}

\emph{E11 (post hoc, specified before computation).} Each score was calibrated by isotonic regression of the
indicator of an error within $\tau$ on the score, fitted on the interior truth named in parentheses, and certified
a target-case when its calibrated probability reached 0.95. Table~\ref{tab:s-e11} gives every score and both
tolerances; intervals are in the analysis outputs.

\begin{table}[!htbp]
\centering
\caption{E11: share certified / false-certified rate, model against calibrated scores.}
\label{tab:s-e11}
\footnotesize\setlength{\tabcolsep}{4pt}\begin{tabularx}{\textwidth}{@{}P{3.6cm}llP{2.2cm}L@{}}
\toprule
Evaluation (score calibration) & $\tau$ & Base rate & Model & Calibrated scores \\
\midrule
Challenge v4, Real (other states) & 5\mm & 0.232 & 28.1\% / 0.082 & $S_p$ 0.1\% / 0.200 ; distance 0.5\% / 0.155 \\
Challenge v4, Real (other states) & 10\mm & 0.020 & 73.3\% / 0.005 & $S_p$ 95.9\% / 0.019 ; distance 97.1\% / 0.019 \\
P2P P, Real (challenge) & 5\mm & 0.073 & 82.0\% / 0.013 & $S_p$ 2.3\% / 0.050 ; distance 1.3\% / 0.008 \\
P2P P, Real (challenge) & 10\mm & 0.027 & 99.3\% / 0.022 & $S_p$ 100.0\% / 0.027 ; distance 100.0\% / 0.027 \\
P2P P, Real (other P2P states) & 5\mm & 0.073 & 82.0\% / 0.013 & $S_p$ 73.8\% / 0.015 ; distance 74.3\% / 0.014 ; depth 0.4\% / 0.168 \\
P2P P, Real (other P2P states) & 10\mm & 0.027 & 99.3\% / 0.022 & $S_p$ 85.1\% / 0.012 ; distance 84.2\% / 0.010 ; depth 100.0\% / 0.027 \\
E7-V open, Sim (library) & 5\mm & 0.042 & 64.1\% / 0.012 & $S_p$ 71.5\% / 0.032 ; distance 74.2\% / 0.030 ; depth 80.4\% / 0.032 \\
E7-V open, Sim (library) & 10\mm & 0.007 & 100.0\% / 0.007 & $S_p$ 91.2\% / 0.005 ; distance 91.7\% / 0.005 ; depth 88.7\% / 0.005 \\
E7-V laparoscopic, Sim (library) & 5\mm & 0.074 & 39.9\% / 0.020 & $S_p$ 14.1\% / 0.026 ; distance 12.9\% / 0.024 ; depth 29.4\% / 0.024 \\
E7-V laparoscopic, Sim (library) & 10\mm & 0.014 & 100.0\% / 0.014 & $S_p$ 85.6\% / 0.010 ; distance 84.8\% / 0.010 ; depth 86.1\% / 0.011 \\
\bottomrule
\end{tabularx}
\end{table}

\emph{E12 (pre-registered; real deformation, simulated anterior observation).} Table~\ref{tab:s-e12} gives the
results by state. States 1 and 2 are phantom A (53 markers), 4 and 5 phantom B (173 and 176). The anterior exposure
left no escalate target in any state. Gross views: mean target error above 10\mm\ (post hoc); in 25 of the 28 the
initial rigid pose was already off by more than 10\mm\ at the targets, and one view's initial ICP diverged (not
converged; no certificate issued). In the gross views the trimmed surface residual at the used pose was a median
1.21\mm\ against 1.14\mm\ at the reference pose (rigid ICP of the whole deformed surface), and lower in 11 of 28. The multi-start ICP ambiguity check (24 starts from the rigid prior;
near-optimal set within 5 to 20\% of the best residual; threshold 2.5 to 10\mm\ of disagreement at the targets)
flagged 2 to 7 of the 28 gross views and 0 to 15 good views.

\begin{table}[!htbp]
\centering
\caption{E12 by state. Planning: coverage of the planning 95\% ellipsoid by the error after exhaustive acquisition,
and share above 5\mm\ among surface-suffices (and escalate) target-cases. Views: 25 partial anterior views per state.}
\label{tab:s-e12}
\scriptsize\setlength{\tabcolsep}{3pt}\begin{tabularx}{\textwidth}{@{}lLLLLLLLL@{}}
\toprule
State & Ant.\ coverage & Ant.\ suffices $>5$ & Half coverage & Half suffices / escalate $>5$ & View coverage & Certified & FC 5\mm & Gross views \\
\midrule
1 & 0.987 & 0.000 & 0.906 & 0.000 / 0.711 & 0.695 & 29.5\% & 0.220 & 6 of 25 \\
2 & 0.956 & 0.030 & 0.755 & 0.000 / 0.778 & 0.660 & 29.7\% & 0.162 & 7 of 25 \\
4 & 1.000 & 0.000 & 0.956 & 0.000 / 0.523 & 0.830 & 26.0\% & 0.102 & 3 of 25 \\
5 & 0.966 & 0.019 & 0.998 & 0.000 / 0.151 & 0.525 & 22.0\% & 0.456 & 12 of 25 \\
\bottomrule
\end{tabularx}
\end{table}

\emph{E13 (pre-registered).} Table~\ref{tab:s-e13} gives the certificates from partial anterior views by radius. Post hoc, two planning-time indices of pose identifiability were computed for all 300 views from
the preoperative surface alone: the point-to-plane Fisher information of the planned patch for the six rigid
parameters (target displacement along the least-determined direction), and a multi-start ICP of the patch onto the
whole preoperative surface (24 starts from the rigid prior; largest target displacement among poses with trimmed
residual at most $\delta$ = 0.5 to 1.5\mm). Their AUC for gross views (42 of 300) was 0.775 and 0.64 to 0.75, against
0.745 for view size, and 0.53 to 0.68 within each radius; the best rule flagged 31 of the 42 gross views but 122 views
in all.

\begin{table}[!htbp]
\centering
\caption{E13 and E12: certificates from partial anterior views by view radius (5\mm). FC: false-certified rate; gate:
certificates withheld for views with surface residual RMS above 1.5\mm. Per-state coverage for states 1, 2, 4, 5.}
\label{tab:s-e13}
\scriptsize\setlength{\tabcolsep}{3pt}\begin{tabularx}{\textwidth}{@{}LLLLLLLL@{}}
\toprule
View & Median points & Gross views & Coverage & Certified & FC & FC with gate & Coverage by state \\
\midrule
30 mm (E12) & 356 & 28 of 100 & 0.677 & 25.3\% & 0.245 & 0.095 & 0.70 / 0.66 / 0.83 / 0.53 \\
45 mm & 743 & 12 of 100 & 0.844 & 42.9\% & 0.108 & 0.013 & 0.83 / 0.64 / 0.83 / 0.92 \\
60 mm & 1172 & 2 of 100 & 0.947 & 61.4\% & 0.020 & 0.008 & 0.81 / 0.83 / 0.98 / 0.99 \\
whole anterior (post hoc) & 2360 & 0 of 12 & 0.967 & 92.1\% & 0.012 & 0.012 & 0.93 / 0.94 / 1.00 / 0.95 \\
\bottomrule
\end{tabularx}
\end{table}

\FloatBarrier
\section{E14: in vivo deformation (DePoLL)}
\label{sec:s-e14}

\begin{figure}[!htbp]
\centering
\includegraphics[width=\textwidth]{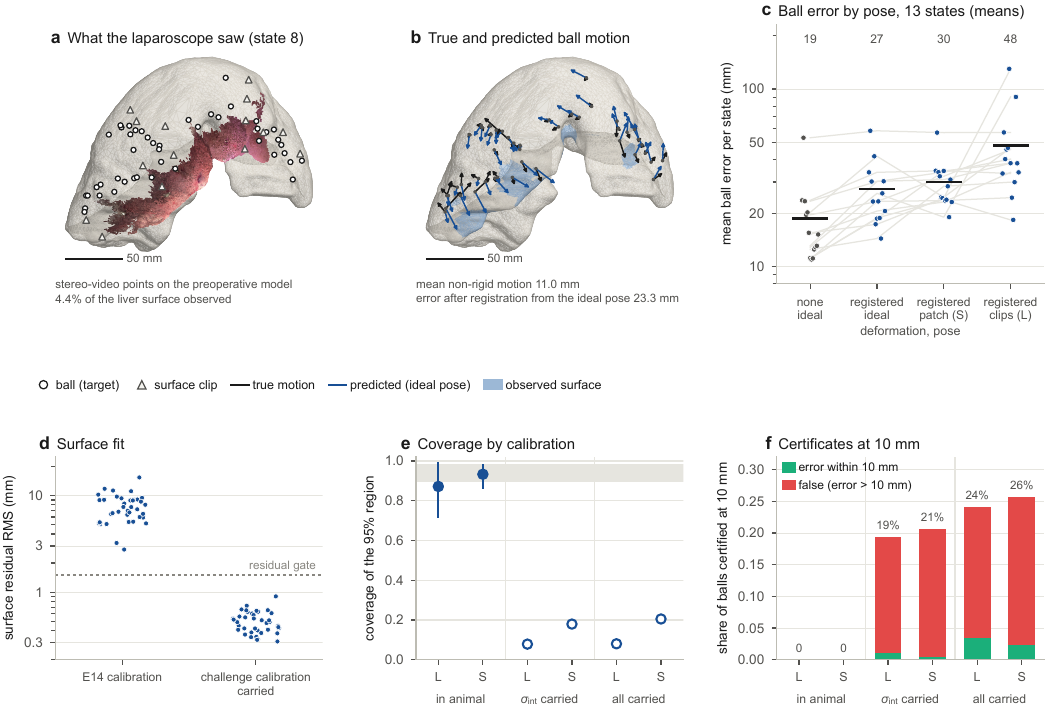}
\caption{In vivo deformation (E14; DePoLL, one porcine liver, 13 states; real stereo-laparoscope
surface). (a) The stereo-video reconstruction of the state with the median observed share, in its own colours, on the
preoperative model, viewed facing the observed patch (posed by the best rigid fit of all markers, which is ground
truth and used for display only); white circles: balls (targets); triangles: surface clips (preoperative positions).
(b) The same view: true ball motion beyond the best rigid fit (black) and the motion predicted by registration from
that ideal pose (blue; post hoc), projected on the image plane; shaded: observed surface. (c) Mean ball error per
state when predicting no deformation under the ideal pose, and after registration under the ideal pose (post hoc),
the surface-only pose (arm S) and the clip pose (arm L, primary); grey lines join states; numbers: means. (d) Surface
residual RMS of every registration (arms L and S and the ideal pose, 39 per calibration) under the E14 surface
calibration and under the challenge calibration carried unchanged (post hoc); dashed: the residual gate fixed before
E12. (e) Coverage of the 95\% region (shaded: the pass range) with the interior error fitted in the animal (leave one
state out; pre-registered, filled, 95\% state-bootstrap interval), carried from the challenge (open), and with every
calibration carried from the challenge (open; post hoc). (f) Share of balls certified at 10\mm, split into
certificates that held and false ones; in every setting 92 to 98\% of all balls were more than 10\mm\ off.}
\label{fig:s-invivo}
\end{figure}

Fig.~\ref{fig:s-invivo} summarizes the in vivo test.

\emph{Data handling (fixed on the pipeline-check state, before any target error).} The state markers are in the
state's CT frame, not the video frame as the dataset description says; the released CT-to-video transforms put 12 of
15 clips of the check state within 5\mm\ of the CT surface. The association reads reference marker $i$ to state
marker $\mathrm{Association}[i]-1$, the opposite of the description. Post hoc, in every state this reading leaves a
mean residual of 12 to 48\mm\ after one rigid fit of the 60 markers, against 53 to 82\mm\ for the documented reading
and for the identity; under one, two and three rigid pieces fitted per state (k-rigid clustering, at least 5 markers
per piece) it leaves 18.6, 13.0 and 9.5\mm, against at least 74.2, 46.3 and 36.9\mm\ for random re-pairings (mean over
states of the lowest of 20). The dataset's segmented-lobe mask carries a single label, so the rigid pieces could not
be matched to anatomical lobes. The evaluation script of the dataset was not used.

\emph{Calibration.} Empirical Bayes on the 13 arm-L surfaces (surface data only; three rounds from the challenge
average) gave $s=9.35$\mm, $\sigma_w=0.081$, $\sigma_m=5.0$\mm\ and $\ell_m=12$\mm\ (both at the upper bounds of their
ranges) and noise-mixture weights 0.85 and 0.15 on 0.1 and 0.5\mm. The leave-one-state-out interior error reached the
30\mm\ bound in 12 of 13 folds in arm L (27.9\mm\ in the other) and was 16.2 to 19.8\mm\ in arm S.

{\sloppy \emph{Post hoc analyses.} (i) Error decomposition: non-rigid motion beyond the best rigid fit of the 60 markers;
pose error of each arm at the balls; error of predicting no deformation under each arm's pose. (ii) Registration from the ideal rigid pose (the best rigid fit,
ground truth), under the E14 calibration and under the challenge calibration. (iii) Every calibration carried from the challenge
(hyperparameters as carried to P2P, $\sigma_{\mathrm{int}}=1.128$\mm), both arms, with the residual gate of the P2P
analysis. (iv) Observed share of the liver surface: surface within
5\mm\ of a kept reconstruction point under the ideal pose.
Table~\ref{tab:s-e14} gives the per-state results.\par}

\begin{table}[!htbp]
\centering
\caption{E14 by state (one animal). Clips: visible clips (arm L); obs.: observed share of the liver surface (\%);
non-rigid: mean ball motion beyond the best rigid fit, with one and with three rigid pieces (mm); rot.: arm-L pose
error (degrees); L and S: mean ball error (mm) and coverage of the 95\% region, interior error fitted leave one state
out; ideal: mean ball error from the ideal pose under the E14 and the challenge calibration (post hoc); RMS: surface
residual of arm L under the E14 and the carried calibration (mm); carr.: share certified at 10\mm\ and its
false-certified rate with every calibration carried from the challenge (post hoc).}
\label{tab:s-e14}
\scriptsize\setlength{\tabcolsep}{1.5pt}\begin{tabularx}{\textwidth}{@{}lLLLLLLLLLLLLL@{}}
\toprule
State & Clips & Obs. & Non-rigid & 3 pieces & Rot. & L error & L cov. & S error & S cov. & Ideal E14 & Ideal chal. & RMS & Carr. \\
\midrule
1 & 9 & 6.1 & 23.6 & 10.1 & 13 & 33.5 & 1.00 & 34.7 & 0.87 & 34.0 & 24.1 & 5.3 / 0.35 & 27\% / 1.00 \\
2 & 9 & 5.3 & 53.2 & 24.6 & 8 & 57.0 & 0.73 & 56.8 & 0.53 & 58.2 & 55.1 & 5.0 / 0.45 & 33\% / 0.87 \\
3 & 3 & 2.9 & 23.4 & 10.3 & 42 & 40.3 & 1.00 & 34.0 & 0.89 & 30.1 & 22.5 & 7.2 / 0.72 & 16\% / 0.86 \\
4 & 6 & 4.4 & 19.6 & 10.2 & 16 & 45.7 & 0.98 & 32.3 & 0.96 & 23.3 & 18.9 & 6.3 / 0.61 & 20\% / 0.89 \\
5 & 5 & 8.1 & 20.2 & 10.5 & 12 & 46.6 & 1.00 & 24.6 & 0.98 & 41.8 & 22.0 & 8.2 / 0.63 & 47\% / 0.95 \\
6 & 3 & 1.4 & 15.5 & 6.5 & 142 & 129.9 & 0.24 & 24.3 & 1.00 & 17.3 & 15.3 & 9.1 / 0.41 & 20\% / 1.00 \\
7 & 3 & 2.6 & 11.2 & 6.8 & 26 & 38.2 & 0.96 & 34.6 & 0.96 & 18.6 & 12.3 & 15.4 / 0.63 & 27\% / 1.00 \\
8 & 3 & 4.4 & 11.0 & 6.7 & 22 & 24.5 & 1.00 & 23.6 & 1.00 & 23.3 & 12.0 & 9.0 / 0.65 & 31\% / 1.00 \\
9 & 5 & 7.2 & 11.1 & 7.1 & 15 & 18.3 & 1.00 & 23.8 & 1.00 & 18.8 & 12.3 & 6.0 / 0.41 & 33\% / 0.40 \\
10 & 3 & 2.8 & 12.5 & 6.6 & 22 & 29.9 & 1.00 & 28.3 & 1.00 & 14.4 & 13.3 & 6.6 / 0.66 & 16\% / 0.14 \\
11 & 4 & 4.8 & 12.9 & 9.7 & 170 & 90.3 & 0.42 & 19.0 & 0.96 & 25.9 & 12.7 & 9.0 / 0.65 & 24\% / 1.00 \\
12 & 6 & 4.5 & 13.1 & 7.4 & 7 & 38.2 & 1.00 & 30.9 & 1.00 & 30.2 & 13.0 & 8.9 / 0.42 & 13\% / 1.00 \\
13 & 4 & 1.8 & 15.2 & 7.5 & 21 & 33.9 & 1.00 & 23.1 & 1.00 & 20.6 & 14.9 & 7.0 / 0.45 & 7\% / 1.00 \\
\bottomrule
\end{tabularx}
\end{table}

\emph{Ideal pose, challenge calibration (post hoc).} From the ideal rigid pose under the challenge calibration the model barely deformed: the mean ball error was 19.1\mm, close to the 18.6\mm\ of predicting no deformation, and larger than it in 7 of 13 states.

\FloatBarrier
\section{E15: held-out calibration and conformal baselines (post hoc, specified before computation)}
\label{sec:s-e15}

\emph{Part A, held-out-phantom surface calibration} (Table~\ref{tab:s-e15a}). Each fold ran protocol P's
calibration rule (start values, sensor profiles, bounds, three rounds) on the other phantom's 60 calibration
crops and registered the held-out phantom's 340 test crops; $\sigma_{\mathrm{int}}=1.128$\mm\ was carried over
from the challenge as in protocol P.
\begin{itemize}
\item \emph{Fitted parameters.} Fold holding out phantom A (fitted on phantom B): $s=1.75$\mm, $\sigma_m=0.29$\mm,
  $\ell_m=10.8$\mm. Fold holding out phantom B (fitted on phantom A): $s=3.89$\mm, $\sigma_m=1.65$\mm, $\ell_m=12$\mm.
  Protocol P (all four states): $s=2.93$\mm, $\sigma_m=0.79$\mm, $\ell_m=12$\mm. In every fit $\sigma_w$ sat at its
  lower bound (0.02\mm), the same sensor profile took more than 99.9\% of the weight, and $\ell_m=12$\mm\ is the
  upper bound.
\item \emph{Pooled intervals} (two-level bootstrap, states then crops, 2000 resamples). Coverage 0.928 (0.823 to
  0.966); false-certified rate 0.036 (0.013 to 0.075) at 5\mm\ and 0.021 (0.004 to 0.066) at 10\mm; certified share
  80\% (76 to 91\%) at 5\mm\ and 96\% (95 to 100\%) at 10\mm; AUC 0.847 (0.804 to 0.947) against 0.819 (0.760 to
  0.910) for SED. Pooled AUCs mix two calibrations, one per phantom, so the per-phantom values are the cleaner
  comparison.
\item \emph{Paired with protocol P} (same crops and resamples): coverage $-0.025$ ($-0.040$ to $-0.013$);
  false-certified rate at 5\mm\ $+0.024$ (0.011 to 0.037) and at 10\mm\ $-0.002$ ($-0.004$ to 0.005); certified
  share at 5\mm\ $-0.022$ ($-0.055$ to 0.086); AUC $-0.084$ ($-0.130$ to 0.030); mean error $+0.33$\mm\ ($-0.26$
  to 0.54).
\item \emph{Reading fixed in the plan.} Pooled coverage in $[0.90,0.98]$ and false-certified rate at 5\mm\ at most
  0.07: both met, so the P2P result did not depend on calibrating on the test states' surfaces. The predicted
  smaller prior scale and lower coverage on phantom A, most of all in state 2, were observed. Not predicted: the
  fold fitted on the larger deformations of phantom A was not conservative on phantom B.
\end{itemize}

\begin{table}[!htbp]
\centering
\caption{E15 part A by stratum: calibrated on the other phantom (protocol P in parentheses, same crops). Real
deformation, simulated observation (P2P in vitro). Cert = share certified; FC = false-certified rate; AUC of
$1-p_t$ / SED for errors above 5\mm; TRE = mean target error.}
\label{tab:s-e15a}
\scriptsize\setlength{\tabcolsep}{3pt}\begin{tabularx}{\textwidth}{@{}Lllllll@{}}
\toprule
Stratum & Coverage & Cert 5\mm & FC 5\mm & FC 10\mm & AUC & TRE (mm) \\
\midrule
Pooled & 0.928 (0.954) & 80 (82)\% & 0.036 (0.013) & 0.021 (0.022) & 0.847 / 0.819 & 2.28 (1.95) \\
Phantom A & 0.845 (0.865) & 91 (83)\% & 0.060 (0.035) & 0.059 (0.054) & 0.946 / 0.885 & 2.82 (3.07) \\
Phantom B & 0.954 (0.980) & 76 (82)\% & 0.028 (0.006) & 0.009 (0.013) & 0.843 / 0.790 & 2.12 (1.61) \\
State 1 & 0.902 (0.920) & 92 (84)\% & 0.026 (0.008) & 0.036 (0.032) & 0.979 / 0.944 & 1.92 (2.23) \\
State 2 & 0.788 (0.810) & 91 (82)\% & 0.093 (0.063) & 0.081 (0.075) & 0.931 / 0.856 & 3.72 (3.91) \\
State 4 & 0.929 (0.969) & 76 (82)\% & 0.047 (0.011) & 0.017 (0.022) & 0.798 / 0.748 & 2.50 (1.90) \\
State 5 & 0.978 (0.991) & 76 (82)\% & 0.009 (0.001) & 0.001 (0.005) & 0.922 / 0.878 & 1.74 (1.33) \\
\bottomrule
\end{tabularx}
\end{table}

\emph{Part B, by fold} (Table~\ref{tab:s-e15b}). The conformal thresholds come from the labelled target-cases
of the other folds: C1's radius $\hat q$ (mm) and C2's threshold $\hat q_u$ on $p_t$. Coverage is that of each
method's 95\% ball.
\begin{itemize}
\item On P2P, phantom A's labels carry the heavy tail of its most deformed state (state 2): 4.6\% of its
  target-cases have $u=1$, 106 of them from its two gross pose failures (the other two are in phantom B). So
  $\hat q_u=1.000$ (0.99994) on phantom B, above every $p_t$ there (at most 0.99979), and C2 certified nothing
  there at 5\mm. Without the two gross crops, $\hat q_u$ would be 0.99982, still above every $p_t$ on phantom B.
\item Phantom B's labels gave $\hat q_u=0.811$. That certified 90\% of phantom A's target-cases at 5\mm, with
  5.9\% false; the model certified 83\% with 3.5\% false.
\item At 10\mm, pooled over folds:
  \begin{itemize}
  \item P2P with the other phantom's labels: model 99\% certified, 2.2\% false; C1 23\%, 6.0\%; C2 90\%, 1.9\%;
    base rate 2.7\%.
  \item P2P with the other three states' labels: C1 certified all (2.7\% false, the base rate) and C2 97\%
    (2.0\%).
  \item Challenge: model 73\%, 0.5\% false; C1 all, 2.0\% (the base rate); C2 68\%, 0.5\%.
  \item Simulation: every method certified every target-case (0.7\% false).
  \end{itemize}
\end{itemize}

\begin{table}[!htbp]
\centering
\caption{E15 part B by held-out fold, $\tau=5$\mm. Cert = share certified; FC = false-certified rate; ---: nothing
certified. P2P and challenge: real deformation (P2P observations simulated); E7-V: simulation only.}
\label{tab:s-e15b}
\scriptsize\setlength{\tabcolsep}{3pt}\begin{tabularx}{\textwidth}{@{}LllllL@{}}
\toprule
Held-out fold & $\hat q$ (mm) / $\hat q_u$ & Base rate & Coverage ours / C1 / C2 & Cert ours / C1 / C2 & FC ours / C1 / C2 \\
\midrule
P2P phantom A (labels: B) & 5.40 / 0.811 & 0.131 & 0.859 / 0.879 / 0.792 & 83 / 0 / 90\% & 0.035 / --- / 0.059 \\
P2P phantom B (labels: A) & 11.39 / 1.000 & 0.056 & 0.974 / 0.988 / 0.994 & 82 / 0 / 0\% & 0.006 / --- / --- \\
P2P state 1 & 6.45 / 0.945 & 0.094 & 0.912 / 0.932 / 0.910 & 84 / 0 / 84\% & 0.008 / --- / 0.009 \\
P2P state 2 & 5.75 / 0.877 & 0.169 & 0.806 / 0.856 / 0.762 & 82 / 0 / 86\% & 0.063 / --- / 0.078 \\
P2P state 4 & 6.69 / 0.977 & 0.069 & 0.961 / 0.952 / 0.969 & 82 / 0 / 78\% & 0.011 / --- / 0.010 \\
P2P state 5 & 8.28 / 0.993 & 0.043 & 0.987 / 0.986 / 0.996 & 82 / 0 / 73\% & 0.001 / --- / 0.000 \\
Challenge state A & 8.34 / 0.972 & 0.186 & 0.949 / 0.977 / 0.963 & 25 / 0 / 19\% & 0.076 / --- / 0.077 \\
Challenge state B & 7.97 / 0.973 & 0.227 & 0.949 / 0.941 / 0.969 & 28 / 0 / 21\% & 0.061 / --- / 0.043 \\
Challenge state C & 7.77 / 0.963 & 0.276 & 0.912 / 0.916 / 0.926 & 30 / 0 / 28\% & 0.088 / --- / 0.079 \\
Challenge state D & 8.19 / 0.965 & 0.238 & 0.923 / 0.963 / 0.938 & 29 / 0 / 25\% & 0.101 / --- / 0.090 \\
E7-V open, test (labels: library) & 4.79 / 0.913 & 0.042 & 0.967 / 0.955 / 0.958 & 64 / 100 / 77\% & 0.012 / 0.042 / 0.020 \\
\bottomrule
\end{tabularx}
\end{table}

\emph{Part B, pooled over folds.} Table~\ref{tab:s-e15conf} gives part B with the folds pooled (discussed in Section~III-A3 of the main text). On P2P with the other phantom's labels, the model's false-certified rate
minus C2's was $-4.6$ points ($-6.1$ to $-1.4$) at 5\mm\ and $+0.3$ points (0.2 to 0.5) at 10\mm.

\begin{table}[!htbp]
\centering
\caption{Certificates against split-conformal certificates calibrated on labelled interior errors (E15 part B;
post hoc, specified before computation). C1: conformal radius of the error, certifying all or no target-cases;
C2: the model with its 0.95 threshold replaced by the conformal quantile of the probability-integral transform.
Coverage is that of the ball each method reports at 95\% (for the model, the ball with model probability 0.95:
0.947, 0.933 and 0.967 on P2P, the challenge and E7-V, against 0.954, 0.937 and 0.966 for the ellipsoids reported in the main text). FC = false-certified
rate at 5\mm; ---: nothing certified. In simulation the conformal radius lay near 5\mm, so the bootstrap
intervals of C1's and C2's certified shares span 0 to 100\%. Real: phantom deformation; Sim: simulation only.}
\label{tab:s-e15conf}
\footnotesize\begin{tabularx}{\textwidth}{@{}P{4.6cm}lLLl@{}}
\toprule
Evaluation (labelled cases) & Base rate & Coverage ours / C1 / C2 & Certified at 5\mm\ ours / C1 / C2 & FC ours / C1 / C2 \\
\midrule
P2P, Real (the other phantom) & 0.073 & 0.947 / 0.962 / 0.947 & 82 / 0 / 21\% & 0.013 / --- / 0.059 \\
P2P, Real (the other three states) & 0.073 & 0.947 / 0.952 / 0.948 & 82 / 0 / 78\% & 0.013 / --- / 0.015 \\
Challenge v4, Real (the other three states) & 0.232 & 0.933 / 0.949 / 0.949 & 28 / 0 / 23\% & 0.082 / --- / 0.074 \\
E7-V open planning, Sim (library; same simulator) & 0.042 & 0.967 / 0.955 / 0.958 & 64 / 100 / 77\% & 0.012 / 0.042 / 0.020 \\
\bottomrule
\end{tabularx}
\end{table}

\FloatBarrier
\section{Deviations and disclosures}
\label{sec:s-deviations}

\begin{itemize}
\item \emph{Challenge.} The pre-registered model failed E1 and E2. Model v4 was designed after seeing all
  112 datasets and is reported as post hoc. Before the plan was fixed, the untuned model was run on six
  datasets to debug the solver. One intermediate revision (per-acquisition smooth errors) failed on its
  first fold and was stopped.
\item \emph{P2P in vitro.} The plan was written after the data were downloaded and inspected (marker
  counts, displacements, depths, surface diagnostics) and before any crop was registered. Evidence was
  computed in an exact low-rank form for speed; it agrees with the dense form to about $10^{-9}$.
\item \emph{P2P in silico.} The E3/E4 plan stated 160 test cases; the test split holds 148 (8 to 10
  deformations per anatomy, a counting error), and every available case ran. The E4 Spearman threshold was
  set without a model-consistent reference (Section~III-C of the main text). The E3/E4 library and the E7-V
  library are the same 5 anatomies; E7-V counts 49 library cases. An early library design (20\mm\ views, rigid
  prior 10\mm\ and $5^\circ$, correlated sensor) gave a single-view error of 9.2\mm, mostly from rigid
  freedom; the views and rigid prior were changed before any test anatomy ran.
\item \emph{E7-V.} The test cases had been used in E3/E4 with the same frozen model; the outcome evaluated
  in E7-V (registration with exhaustive access) had not been computed for any test case. Arm F was added
  after the library pilot and before any test case.
\item \emph{E8.} Both sources' surface-only outcomes were known (E1 v4, P2P validation); the escalation
  outcome had not been computed for any test case. The challenge model is of post hoc design. Two challenge
  test datasets were run once in a timing pilot; their outputs were deleted without being inspected. The
  per-target analysis and the 10\mm\ diagnosis are post hoc.
\item \emph{E9.} The 0.5\mm\ outcomes (E7-V) were known; the 0.1\mm\ outcome had not been computed for any test
  case. The sensor level was chosen before the run and not tuned.
\item \emph{E10.} Added after the post hoc per-target analysis of E8, which motivated it; the correlated-model
  outcome had not been computed for any case when the plan was fixed. The independent-model escalation on
  both sources (E8) had been seen. Under leave one state out, every state's surface-only target errors enter
  the other three folds' length fits, as for $\sigma_{\mathrm{int}}$. The first launch crashed before writing
  any output (a negative random-seed key); the key was changed and nothing else.
\item \emph{E11.} Specified after every input had been seen (target errors, $p_t$, scores) and before the
  comparison was computed; reported as post hoc. No go/no-go decision depended on it.
\item \emph{E12.} Designed after every P2P result was known (protocol P, E8, E10); no E12 observation had been
  registered and no E12 target error or planning probability computed when the plan was fixed. Data facts used
  for the design: point counts of the crop union and the anterior fraction. The diagnosis of the failed partial
  views, the residual gate, the multi-start ambiguity check and the residual comparison at the reference pose are
  post hoc.
\item \emph{E13.} Added after E12's failure and its diagnosis; the radii were chosen after seeing that 30\mm\ views
  failed and that exhaustive anterior acquisition gave valid certificates (post hoc check). The views are fresh draws of
  the same four deformation states.
\item \emph{E14.} Designed after every phantom result was known (E12, E13). One state was used before the plan was
  fixed to check the pipeline (model size, timing, surface residuals, convergence) and to settle the marker frames
  and the association, which needed the rigid-fit residual of that state's markers; no registration's target error
  was computed. The analysis ran exactly as fixed (plan and code hashed before the run). One archive was cut by the
  server during download and resumed; its checksum matched. The failure diagnosis, the ideal-pose and
  carried-calibration registrations, the observed-share and piecewise-rigid analyses are post hoc.
\item \emph{E15.} Specified after every input had been seen (protocol P, challenge v4 and E7-V outputs, E11) and
  before any E15 calibration, registration or conformal threshold was computed; reported as post hoc. Amendment 1,
  adding the E7-V contrast, was fixed 13 minutes later, before any threshold or probability-integral transform was
  computed. The first part B run stopped at its own consistency check before any result: the E7-V files store the
  access covariance without $\sigma_{\mathrm{int}}^2 I$, which the loader now adds; the recomputed probabilities
  then matched the stored ones exactly on every source. No go/no-go decision depended on E15.
\item \emph{Method text revised after results.} The model-limited branch of the decision rule was added after
  the pre-registered analyses, which reported its targets as escalate. The sentence defining the
  sensor-limited part against the model's noise budget (Section~III-C of the main text) was added after E9,
  and the sentence in Section~II-D of the main text on a correlated interior error letting a nearby landmark
  inform a target's own model error after E10.
\item \emph{E7 rerun.} E7 was first run with the load basis's default rigid prior and re-run with the primary
  prior (2\mm, $1^\circ$) after review; no reported share changed by more than one percentage point.
\end{itemize}

\FloatBarrier

\end{document}